\documentclass[10pt,a4paper]{article}
\usepackage[margin=23mm,headheight=14pt]{geometry}
\usepackage{newtxtext,newtxmath}
\usepackage{graphicx,booktabs,amsmath,array,tabularx,microtype,xcolor}
\usepackage{enumitem,fancyhdr,caption,float,placeins,flafter,needspace}
\usepackage[colorlinks=true,linkcolor=blue!45!black,citecolor=blue!45!black,urlcolor=blue!45!black]{hyperref}
\hypersetup{pdftitle={Kwen: From Post-Trained Qwen to Fixed-State Recurrence},pdfauthor={Jiajun Huang, Chengyuan Li, Feiyu Yin, TungYu Yeung}}
\renewcommand{\arraystretch}{1.12}

\setlist[itemize]{leftmargin=1.5em,itemsep=2pt,topsep=3pt}
\newcommand{\kwen}{Kwen}
\title{\textbf{Kwen: From Post-Trained Qwen\\to Fixed-State Recurrence}}
\author{Jiajun Huang, Chengyuan Li, Feiyu Yin, TungYu Yeung}\date{}
\begin{document}
\begin{center}
\vspace*{3mm}
{\LARGE\bfseries Kwen: From Post-Trained Qwen\\[3pt]to Fixed-State Recurrence\par}
\vspace{3mm}
{\footnotesize
\setlength{\tabcolsep}{3pt}
\begin{tabular}{cccc}
 \textbf{Jiajun Huang} & \textbf{Chengyuan Li} & \textbf{Feiyu Yin} & \textbf{TungYu Yeung} \\
 \texttt{huangjj0217@gmail.com} & \texttt{themesmerizinglight@gmail.com} & \texttt{yinfy0822@163.com} & \texttt{tungyuyoung@gmail.com}
\end{tabular}\par}
\vspace{4mm}
\end{center}
\thispagestyle{plain}

\begin{abstract}
Full attention lets language models access any past token, but its key-value (KV) cache grows with context length. Kimi Delta Attention (KDA) avoids this growth by compressing key-value pairs into a fixed-size recurrent state, but later updates can overwrite earlier associations before a relevant query arrives, impairing long-range retrieval. We propose Kwen (\textbf{K}DA reborn in Q\textbf{wen}), a fully recurrent model obtained by converting post-trained Qwen3.5 teachers. Kwen replaces the teacher's Gated Delta Network (GDN) layers with ordinary KDA and the teacher's full-attention layers with expanded-state KDA (ES-KDA), doubling the recurrent state capacity at those former attention layers. We transfer compatible teacher projections and GDN decay parameters, then adapt the replacement mixers under teacher supervision before fine-tuning the full model. Together, state expansion and parameter transfer support capability recovery after full attention is removed. At 2B and 4B scales, the converted models recover substantial performance on knowledge, mathematics, and coding tasks, with particularly strong recovery on knowledge and mathematics. Reasoning-intensive tasks improve more gradually. On RULER, Kwen 4B averages 96.5\% over nine tasks and six input lengths from 4K to 128K while keeping request-state allocation fixed. At 128K input tokens, its request cache is 131 MiB compared with 4,158 MiB for Qwen3.5-4B, while optimized end-to-end runtime is 1.65$\times$ faster. These results characterize teacher-guided conversion as a deployment-oriented approach for obtaining fixed-state recurrent models from post-trained hybrid language models.
\end{abstract}

\begin{figure}[H]
\centering
\includegraphics[width=\linewidth]{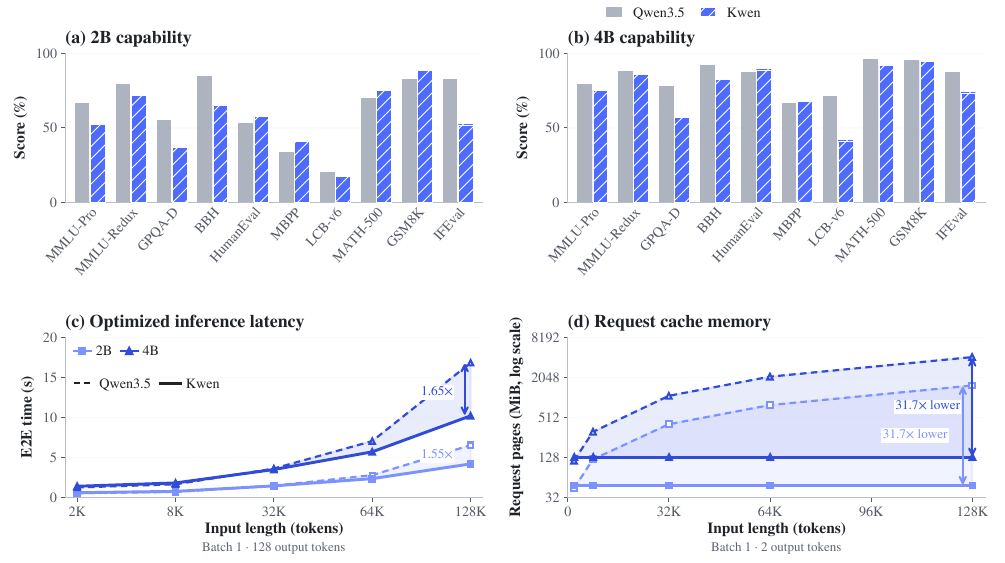}
\caption{Capability and inference overview at 2B and 4B. Top: Stage 1 CE students against Qwen3.5 on ten tasks from the think-mode comparison. Bottom: optimized RTX 4090 runtimes. E2E latency uses batch one and 128 output tokens. Request cache memory is measured with batch one and two output tokens, including page padding but excluding weights, activations, and workspaces.}
\label{fig:overview}
\end{figure}

\section{Introduction}
Full attention is central to modern language models because it lets each query retrieve information directly from any earlier token~\cite{attention}. During prefill, the computational cost of full attention grows quadratically with sequence length~\cite{flash}. During decoding, the key-value (KV) cache grows with every new token~\cite{vllm}.

Sparse attention reduces the number of keys and values that each query reads. For example, Quest selects a subset of cache pages for each query but keeps the remaining pages available for future queries~\cite{quest}. Hybrid models such as Jamba and Kimi Linear interleave recurrent layers with a smaller number of attention layers~\cite{jamba,kimi}. Both sparse attention and hybrid models still retain a KV cache that grows with the input, whereas a sliding window bounds the cache by evicting older entries at the cost of losing direct access to those tokens~\cite{mistral}.

Linear recurrent layers avoid this growth by updating a fixed-size state as each token arrives~\cite{linear,mamba,ssd,gdn}. Kimi Delta Attention (KDA) stores key-value associations in a recurrent matrix and learns how quickly each channel forgets them~\cite{kimi}. KDA must decide what to retain before it knows which associations future queries will need. Consider a document that lists the authors of many reports. Full attention can look up a report's author once the reader names the report. KDA must encode each association as it reads the list. As more associations share the same state, long-range retrieval can degrade~\cite{based,retrieval_distill}.

A larger recurrent state can accommodate more associations, but expanding every layer increases the memory cost of each request. Which layers need the extra capacity? We study this question by converting Qwen3.5~\cite{qwen35}, a post-trained model that interleaves Gated Delta Network (GDN) layers~\cite{gdn} with full attention, to full recurrence. This setting lets us reuse the model's learned representations~\cite{t2r,mohawk,lolcats}. In this model, recurrent layers can help form a query that a subsequent full-attention layer uses to retrieve specific tokens~\cite{linearquery}. The recurrent layers already work with a compressed history. Once full attention is removed, the layer that performed the retrieval must store the associations it would otherwise retrieve from the KV cache.

To address these limitations, we propose \textbf{Kwen}, which converts a post-trained Qwen3.5 teacher into a fully recurrent model through layerwise state expansion and teacher-parameter transfer. Rather than expanding every layer, Kwen follows the teacher's layer roles: its GDN layers become ordinary KDA, while the layers that previously performed retrieval become expanded-state KDA (ES-KDA), whose state capacity is doubled. Each layer keeps a fixed-size state as the context grows. We initialize the replacement mixers from compatible teacher projections and decay parameters, so the student starts from the teacher's learned memory operations, and we initialize the new ES-KDA decay channels to span multiple timescales because full attention provides no recurrent decay rule. Freezing the inherited backbone while adapting these mixers limits error accumulation across layers; we then fine-tune the full model on instruction data.
After this two-stage adaptation, Kwen 4B reaches 89.02\% on HumanEval and 67.80\% on MBPP in think mode, compared with 87.80\% and 66.60\% for Qwen3.5-4B, and the 2B model shows similar gains. The largest remaining capability gaps are on reasoning-intensive tasks such as LCB-v6 and GPQA-Diamond. On long-context retrieval, Kwen 4B remains close to the teacher from 4K to 128K while keeping a fixed-size per-request state, so its runtime advantage over Qwen3.5-4B widens at longer contexts. These results show that direct conversion can preserve much of the teacher's capability while replacing a growing KV cache with a fixed-size recurrent state.

\Needspace{11\baselineskip}
Our contributions are:
\begin{itemize}
\item \textbf{Direct conversion of hybrid models.} We reuse the teacher's parameters and expand the recurrent state at former attention layers, preserving learned representations and memory operations in a fully recurrent architecture.
\item \textbf{Capability recovery through two-stage adaptation.} Mixer adaptation with a frozen backbone followed by full-model CE training recovers broad knowledge and mathematics, while short-form code generation matches or exceeds the teacher on HumanEval and MBPP in think mode. A 2B CE+KL comparison quantifies recipe trade-offs, and 0.8B ablations examine the supporting mechanisms.
\item \textbf{Long-context retrieval with fixed-size recurrent states.} Retrieval and exact-match evaluations assess the information retained by recurrent states, while deployment measurements demonstrate constant measured request-cache occupancy and GPU latency gains on long inputs.
\end{itemize}

\Needspace{9\baselineskip}
\section{Related Work}
\paragraph{Efficient sequence architectures.}
Efficient sequence models address attention cost through execution efficiency, restricted history, and recurrent computation. FlashAttention reduces memory traffic for exact attention~\cite{flash}, while Mistral limits explicit history through sliding-window attention~\cite{mistral}. Linear attention and selective state-space models represent history through recurrent states~\cite{linear,mamba,ssd}. Matrix-state architectures improve memory updates through data-dependent retention, delta-rule learning, and adaptive forgetting~\cite{gla,deltanet,gdn}. KDA further introduces channel-wise forgetting~\cite{kimi}. Hybrid models such as Jamba and Kimi Linear combine recurrent layers with explicit attention~\cite{jamba,kimi}. Kwen starts from a GDN--attention hybrid and converts both layer types into a fully recurrent architecture.

\paragraph{Conversion and hybrid design.}
Transformer-to-RNN conversion established mixer replacement followed by adaptation~\cite{t2r}. Mamba in the Llama reuses attention projections and progressively distills a hybrid student~\cite{conversion}. Hedgehog learns features that mimic softmax attention~\cite{hedgehog}, Liger develops gated recurrent replacements~\cite{liger}, and Lizard introduces learnable memory-control modules~\cite{lizard}. Direct conversion of post-trained teachers is explored by Llamba, which distills Llama teachers into Mamba-based recurrent models~\cite{llamba}, and RADLADS, which converts Qwen models into RWKV variants through weight transfer and staged training~\cite{radlads}. A related line retains selected attention layers: HALO and PostNAS optimize hybrid configurations~\cite{halo,postnas}, while FlashMorph and FlashMorph2 learn layer selection through continuous gates and sampled discrete architectures, respectively~\cite{flashmorph,flashmorph2}. Kwen instead uses the original hybrid teacher's layer roles to configure ordinary and expanded-state KDA mixers, replacing all explicit attention history with recurrent states.

\paragraph{Parameter reuse and memory initialization.}
Projection reuse provides a natural initialization for converted mixers~\cite{conversion,radlads}. Recurrent dynamics also require suitable initialization: Taylor-Calibrate uses teacher attention statistics to calibrate timescales and gates~\cite{taylor}, while DAMI jointly configures memory timescales and input sensitivity in gated recurrences, including GDN and KDA~\cite{dami}. Kwen transfers both the teacher's existing recurrent components and its attention projections. This reuse is paired with a mapping from head-wise to channel-wise decay parameters and initialization of the added ES-KDA components, preserving learned memory operations while assigning additional capacity to former attention positions.

\paragraph{Staged adaptation and distillation.}
Knowledge distillation transfers supervision through teacher output distributions~\cite{distill}. MOHAWK progressively aligns mixing matrices, block hidden states, and model predictions~\cite{mohawk}. LoLCATs separates attention-output matching from low-rank capability recovery~\cite{lolcats}. Hybrid xLSTM distillation combines layer-wise alignment with full-model CE/KL adaptation and optional merging of domain-specialized students, including those derived from teacher models~\cite{xlstm_distill}. Kwen adapts this staged-training principle to the two mixer roles of its hybrid teacher. Token, distribution, and block-exit supervision first adapt the replacement mixers with a frozen backbone. Full-model CE training then recovers task capabilities at 2B and 4B. A complementary 2B CE+KL comparison examines the balance of recovered capabilities.

\paragraph{Long-context retrieval and fixed-cache references.}
RULER probes long-context capability through varied retrieval and related tasks~\cite{ruler}. Retrieval-aware distillation preserves retrieval-critical attention heads and finds that this retained attention permits smaller recurrent states~\cite{retrieval_distill}. LinearQuery further identifies a cooperative retrieval mechanism in Qwen3.5 and other hybrid models: recurrent layers construct query representations that guide softmax attention's lookup~\cite{linearquery}. NoteBank takes a complementary approach by storing sparse text evidence and replaying retrieved passages through the model~\cite{notebank}. Sliding-window attention with attention sinks provides a strong fixed-cache reference without retraining~\cite{swa_sink}. Kwen studies retrieval using the converted model's fixed recurrent states, combining inherited memory operations, expanded states, and two-stage adaptation. Retrieval across input lengths, stage-wise comparisons, and strict exact-match probes connect this design to the storage and latency benefits measured in deployment.

\section{Method}
Kwen converts a hybrid teacher into a fully recurrent student through three connected steps. First, we preserve the teacher's backbone structure and replace its GDN and attention mixers with ordinary and expanded-state KDA, respectively (Section~\ref{sec:architecture}). Second, we transfer compatible teacher parameters and initialize the added recurrent components (Section~\ref{sec:initialization}). Third, mixer adaptation with a frozen backbone establishes the new memory operations, followed by full-model training to recover task capabilities. Together, these steps adapt the teacher's learned computation to fixed-size history states.

\subsection{Model Architecture}\label{sec:architecture}
\begin{figure}[htbp]
\centering
\includegraphics[width=0.92\linewidth]{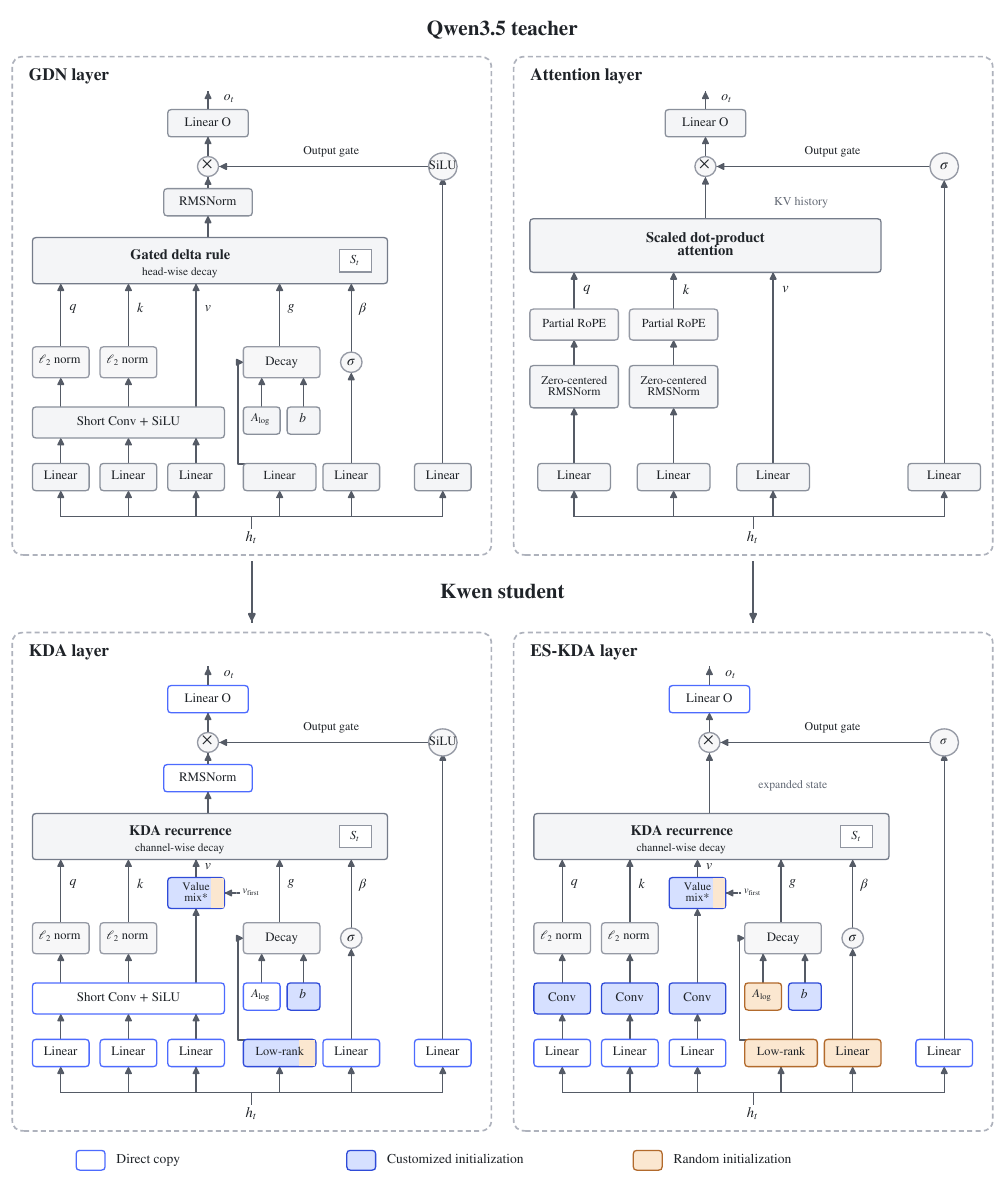}
\caption{Mixer architecture and parameter transfer from Qwen3.5 to Kwen. The FFNs, backbone normalization, and residual connections are omitted. $\sigma$ denotes sigmoid. Value mixing (*) reuses first-layer values in subsequent layers. A narrow amber strip marks the random component of a mixed block. Section~\ref{sec:initialization} specifies the parameter mappings.}
\label{fig:architecture}
\end{figure}

We use Qwen3.5 models as teachers~\cite{qwen35,qwen35_models}. Each teacher repeats a four-layer group comprising three GDN layers followed by one full-attention layer. Conversion replaces the GDN mixers with ordinary KDA and the attention mixer with expanded-state KDA (ES-KDA), yielding a group of three KDA layers and one ES-KDA layer (Figure~\ref{fig:architecture}). The surrounding feed-forward networks (FFNs), backbone normalization layers, and residual connections retain their structure. Ordinary KDA inherits the teacher's recurrent components, while ES-KDA provides additional memory capacity at positions that previously accessed explicit token history.

Both mixer types use the KDA recurrence~\cite{kimi}, which updates a matrix state for each value head. In the evaluated configurations, an ordinary layer has $H$ value heads with $128\times128$ state matrices, while ES-KDA has $H/2$ heads with $256\times256$ matrices. The corresponding matrix-state capacities are $H\cdot128^2$ and $(H/2)\cdot256^2$, so ES-KDA has twice as many recurrent matrix elements per layer. Here $H_q$ is the teacher's query/key head count and $H_a$ the attention query-head count; in the evaluated models $H_a=H/2$, with $(H,H_q,H_a)=(16,16,8)$ for 2B and $(32,16,16)$ for 4B. This allocation concentrates capacity at former attention positions while keeping the other three layers in each group smaller. The matrix dimensions are independent of history length. Causal convolutions also retain only a fixed local history.

Both mixers use query/key $\ell_2$ normalization, channel-wise decay, gated writing, and bias-free causal short convolutions. Ordinary KDA applies SiLU after its packed query/key/value convolution. ES-KDA uses separate query, key, and value convolutions without this activation and retains the attention-compatible projection geometry for parameter transfer. The ES-KDA configuration uses no explicit positional embedding. In subsequent layers, a gated value-residual connection mixes the current values with those from the first layer. Section~\ref{sec:initialization} describes how these components inherit teacher parameters or are initialized for adaptation.

\subsection{Teacher-Compatible Parameter Transfer}\label{sec:initialization}
Kwen is initialized from the teacher so that Stage 0 adapts an existing model rather than reconstructing one from scratch. Each parameter group is handled with one of three operations: copy, remap, or neutralize.
\begin{itemize}[leftmargin=1.4em,itemsep=1pt,topsep=2pt]
\item \textbf{Copy}: the parameter plays the same role after conversion and is transferred unchanged.
\item \textbf{Remap}: the role is unchanged but the parameterization is not, so the teacher tensor is embedded into the student's parameterization.
\item \textbf{Neutralize}: the component has no counterpart in the other model, so student-only parameters start from neutral values and teacher-only components are dropped.
\end{itemize}

These operations preserve the transferred computation while leaving the new recurrent capacity to be shaped during adaptation. Every copied projection therefore computes the same affine map it computed in the teacher, and decay values reproduce the teacher's for the same hidden input (Eq.~\eqref{eq:decay-preserve}). The main exception is the memory operator at former attention layers, which is replaced rather than transferred (Section~\ref{sec:architecture}).

\paragraph{Copy.}
Token embeddings and the tied output head, the backbone RMS norms, the FFN gate/up/down projections, and the GDN mixer norm are copied verbatim. So are the GDN mixer's joint Q/K/V projection, short convolution, output gate, write gate, output projection, and log-rate $A_{\log}$, all of which keep their meaning under the KDA recurrence. At former attention layers the conversion preserves the teacher's query-head geometry ($H_a$ heads of width $d_e=256$), so the packed Q/output-gate projection and the output projection transfer without reshaping.

\paragraph{Remap.}
Two conversions keep the teacher's projection maps intact while changing how they are represented in the student.

\emph{Decay.} The teacher parameterizes forgetting per head; KDA parameterizes it per channel. Let $W_T\in\mathbb R^{H\times D}$ be the teacher's head-wise decay projection for hidden width $D$ and $H$ value heads, and let $R_{d_o}$ repeat each row $d_o=128$ times. The lift $R_{d_o}(W_T)$ is exact, but the student's decay projection is a product of two linear maps, so the lifted matrix has to be represented in factored form rather than stored directly. Because $R_{d_o}(W_T)$ has rank $H$ and $r=128\ge H$, that matrix lies inside the student's representable set, and its factors can be recovered rather than approximated. The teacher matrix is factorized in FP64, $W_T^\top=U\Sigma V^\top$, and $\Sigma^{1/2}$ is split between the two factors,
\begin{equation}
 B_{1:q,:}=\Sigma_q^{1/2}U_q^\top,\qquad
 A_{:,1:q}=R_{d_o}(V_q\Sigma_q^{1/2}),\qquad q=\min(H,r).
 \label{eq:decay-init}
\end{equation}
Here $B$ and $A$ are the first and second factors of the student's decay projection. All three configurations use $r=128\ge H$, retaining every teacher singular mode. Extra rows of $B$ keep their random initialization and the corresponding columns of $A$ are zero, so the extra directions do not contribute to the initial decay, and $AB=R_{d_o}(W_T)$ exactly before storage rounding. The log-rate $a_h=A_{\log,h}$ is copied and the teacher bias is repeated across channels, $b_{h,c}=b^{\mathrm{tea}}_h$. For the same input $x$, the initial channel-wise log-decay is therefore
\begin{equation}
 g^S_{h,c}(x)=-e^{a_h}\operatorname{softplus}\!\left((ABx)_{h,c}+b_{h,c}\right)
 \simeq -e^{a_h}\operatorname{softplus}\!\left((W_Tx)_h+b^{\mathrm{tea}}_h\right).
 \label{eq:decay-preserve}
\end{equation}

\emph{Key--value grouping.} ES-KDA matches the teacher's query-head count $H_a$ and head width $d_e=256$, so each of the $G=H_a/4$ teacher KV heads feeds exactly four recurrent query heads. Each KV head is copied verbatim to its four associated heads, which gives every recurrent head its own K/V projections and its own $256\times256$ state. The shared key--value representation of each teacher KV head thus becomes four independently evolving memories, preserving the teacher's K/V projection directions while adding capacity. The teacher's learned Q/K normalization and rotary position encoding have no counterpart under the recurrence and are dropped; the KDA kernel supplies $\ell_2$ normalization and recurrent memory dynamics~\cite{kimi,fla}, and token order is carried by the state update rather than by an explicit embedding.

\paragraph{Neutralize.}
ES-KDA's causal convolutions start as identity filters, so the copied Q/K/V projections initially compute exactly the maps they computed in the teacher. Its write-gate weights are drawn small, placing the sigmoid near $1/2$ for small logits. Its per-channel timescales $\tau_c$ are logarithmically spaced from 4,096 to 262,144 and randomly permuted, so channels span a broad range of forgetting rates rather than clustering by index. Because the schedule is expressed through the head-wise log-rate $a_h$, setting
\begin{equation}
 b_{h,c}=\log\!\left(\operatorname{expm1}(e^{-a_h}/\tau_c)\right)
 \quad\Longrightarrow\quad g_{h,c}(0)=-1/\tau_c
 \label{eq:timescale}
\end{equation}
establishes the schedule at zero input, while small random decay projections allow subsequent input-dependent adaptation. New decay and write-gate parameters are initialized within teacher KV groups and repeated across the associated recurrent heads, mirroring the grouped K/V transfer. In both mixer types the added value-residual projections are random with a zero mixing scale, so each layer starts by using only its own value stream. Section~\ref{sec:ablations} evaluates the GDN-to-KDA conversion and attention-projection reuse.

\begin{table}[htbp]\centering\footnotesize
\caption{Teacher-to-student parameter transfer in three tiers. \emph{Copy} keeps the parameter unchanged, \emph{Remap} changes its parameterization but not its role, and \emph{Neutralize} handles components without a counterpart: new parameters start from neutral values and teacher-only parameters are dropped. A backslash marks an absent correspondence.}\label{tab:initialization}
\setlength{\tabcolsep}{3.5pt}\renewcommand{\arraystretch}{1.10}
\begin{tabularx}{\linewidth}{@{}>{\raggedright\arraybackslash}p{.22\linewidth}>{\raggedright\arraybackslash}p{.22\linewidth}>{\raggedright\arraybackslash}p{.20\linewidth}>{\raggedright\arraybackslash}X@{}}\toprule
\textbf{Teacher parameters} & \textbf{Student parameters} & \textbf{Parameter shape} & \textbf{Initialization}\\\midrule
\multicolumn{4}{@{}l}{\textbf{Tier 1: copy (role unchanged)}}\\\addlinespace[1pt]
Token embeddings and tied output head & Token embeddings and tied output head & Shared $V\times D$ weights & Copy from teacher.\\
Backbone RMS norms and GDN mixer norm & Backbone RMS norms and KDA mixer norm & $D$ or ordinary head width & Copy from teacher.\\
FFN gate, up, and down projections & FFN gate, up, and down projections & $D\!\to\!d_{\rm ff}$ and $d_{\rm ff}\!\to\!D$ & Copy from teacher.\\
GDN Q/K/V projection and short convolution & KDA Q/K/V projection and short convolution & $D\!\to\!(2H_q+H)d_o$, kernel 4 & Copy from teacher.\\
GDN output, write gate, norm, and output projection & KDA output, write gate, norm, and output projection & Hidden-to-head and head-to-hidden maps & Copy from teacher.\\
GDN log-rate $A_{\log}$ & KDA log-rate $A_{\log}$ & $H$ & Copy from teacher.\\
Attention Q/output-gate and output projections & ES-KDA Q/output-gate and output projections & $D\!\to\!2H_a d_e$, $H_a d_e\!\to\!D$ & Copy from teacher, geometry preserved.\\\midrule
\multicolumn{4}{@{}l}{\textbf{Tier 2: remap (same role, new parameterization)}}\\\addlinespace[1pt]
GDN decay projection and bias & KDA channel-wise decay factors and bias & Head-wise to channel-wise & Exact rank-$H$ lift via balanced SVD factors (Eq.~\eqref{eq:decay-init}).\\
Attention K/V projections & ES-KDA K/V projections & KV heads to recurrent heads & Copied verbatim; each KV head replicated across its four recurrent heads.\\\midrule
\multicolumn{4}{@{}l}{\textbf{Tier 3: neutralize (no counterpart)}}\\\addlinespace[1pt]
Attention Q/K normalization and RoPE & $\backslash$ & $\backslash$ & Dropped; replaced by $\ell_2$ normalization and recurrent order encoding.\\
$\backslash$ & ES-KDA convolution and new recurrent parameters & Kernel 4, decay/gate factors & Identity convolution; log-spaced timescale schedule (Eq.~\eqref{eq:timescale}); KV-grouped gate initialization.\\
$\backslash$ & Value-residual projection and mixing scale & Low-rank map, scalar & Random projection with zero mixing scale; no-op at step zero.\\
\bottomrule
\end{tabularx}
\end{table}
\FloatBarrier

\subsection{Training Recipe}
Training first adapts the replacement mixers while keeping the inherited backbone fixed, then updates the full student to recover task capabilities. The teacher supplies the initial parameters and the supervision for Stage 0. Stage 1 uses supervised CE for the main 2B/4B models, with an additional CE+KL recipe evaluated at 0.8B and 2B.

\subsubsection{Stage 0: Mixer Adaptation}
Stage 0 freezes the teacher and the student's inherited embeddings, output head, FFNs, and backbone normalization weights. All replacement mixers, including their copied parameters and newly initialized components, are trainable. Teacher and student process the same token sequences along separate hidden-state trajectories, allowing supervision to account for conversion errors accumulated across layers.

Let $\mathcal D$ contain valid within-document next-token positions, and let $\mathcal C\subseteq\mathcal D$ contain positions with target labels. For a target $y_t$ following the observed prefix $x_{\le t}$, define
\begin{equation}
\mathcal L_{\rm CE}(\mathcal C)=-\frac{1}{|\mathcal C|}\sum_{t\in\mathcal C}
\log p^S(y_t\mid x_{\le t}).
\end{equation}
Let $p^T_\tau$ and $p^S_\tau$ denote teacher and student distributions at temperature $\tau$. For distillation, teacher and student share the same pruned vocabulary (Section~\ref{sec:training-data}), so these distributions are defined over identical tokens. The full Stage 0 objective is
\begin{align}
\mathcal L_0 &= \lambda_{\rm CE}\mathcal L_{\rm CE}(\mathcal C)
 +\lambda_{\rm KL}\mathcal L_{\rm KL}+\mathcal L_{\rm feat},\\
\mathcal L_{\rm KL} &= \frac{\tau^2}{|\mathcal D|}\sum_{t\in\mathcal D}
 D_{\rm KL}\!\left(p^T_\tau(\cdot\mid x_{\le t})\,\Vert\,p^S_\tau(\cdot\mid x_{\le t})\right).
\end{align}
We use $\tau=2$ and $\lambda_{\rm CE}=\lambda_{\rm KL}=1$ for the full Stage 0 objective. CE follows the target-label mask supplied by each training example, while KL uses the valid positions in $\mathcal D$. Packed examples retain their document boundaries: causal computation is isolated between documents, and padding and cross-document next-token predictions are excluded from supervision.

Feature supervision is applied at the exits of the four-layer groups, after the ES-KDA mixer, residual connections, and FFN. Let $\mathcal B$ denote these exits, $h^T_{\ell,t}$ and $h^S_{\ell,t}$ the corresponding teacher and student hidden states, and $d$ the hidden width. Intermediate alignment uses normalized root-mean-square error:
\begin{equation}
\mathcal L_{\rm feat}=\frac{1}{|\mathcal B|}\sum_{\ell\in\mathcal B}
\frac{\sqrt{\frac{1}{|\mathcal D|d}\sum_{t\in\mathcal D}\|h^S_{\ell,t}-h^T_{\ell,t}\|_2^2}}
{\sqrt{\frac{1}{|\mathcal D|d}\sum_{t\in\mathcal D}\|h^T_{\ell,t}\|_2^2}}.
\end{equation}
The error and teacher-energy terms are averaged over valid positions and hidden dimensions before taking square roots, with a positive numerical floor for stability. The resulting ratios are averaged across block exits. CE supplies target-token supervision, KL transfers the teacher's output preferences, and feature matching aligns the accumulated computation at former attention boundaries.

\subsubsection{Stage 1: Full-Model Adaptation}
Stage 1 initializes the student from its Stage 0 checkpoint and unfreezes all student parameters, allowing the backbone and recurrent memory to adapt jointly. With $\mathcal A\subseteq\mathcal D$ denoting assistant-supervised positions, the objective is
\begin{equation}
\mathcal L_1=\mathcal L_{\rm CE}(\mathcal A)+\lambda_{\rm KL}\mathcal L_{\rm KL}.
\end{equation}
The main 2B/4B recipe sets $\lambda_{\rm KL}=0$, so training uses assistant-token CE without a teacher forward pass. The complementary 2B CE+KL recipe retains a frozen teacher and sets $\lambda_{\rm KL}=1$ with $\tau=2$. CE is normalized over assistant-supervised positions, while KL is normalized over valid within-document positions, including prompt tokens. Feature supervision is disabled in Stage 1. This stage lets the full model adjust its representations to recurrent computation, and the two recipes provide a comparison of the capability balance obtained with and without continued distribution supervision.

\section{Experiments}\label{sec:experiments}
We evaluate whether direct conversion preserves instruction-model capabilities and delivers the inference benefits of fixed recurrent memory. We measure capability recovery and long-context retrieval at 2B and 4B, and strict exact match at 4B. Training ablations examine how parameter initialization, supervision, and state capacity contribute to recovery. GPU measurements then characterize the resulting latency and memory costs, including the trade-off between recurrent decoding and prefill.
\subsection{Experimental Setup}
Our main experiments evaluate Kwen 2B and Kwen 4B, converted from Qwen3.5 teachers at the corresponding scales. Kwen 0.8B provides a smaller-scale reference trained through both stages and supports controlled ablations. Table~\ref{tab:scale-ledger} summarizes the parameter counts and layer composition. Kwen 0.8B and Kwen 2B repeat the three-KDA/one-ES-KDA group six times. Kwen 4B repeats it eight times.

\paragraph{Vocabulary reduction.}
We prune the original Qwen3.5 vocabulary to 111,488 tokens, retaining coverage for mathematics, code, Chinese, and English, and reduce the student embedding and output-head parameter matrices accordingly. For distillation, we instantiate the teacher over the same 111,488-token vocabulary, remapping its token embeddings to the pruned vocabulary, so teacher and student operate on identical token sequences and the Stage 0 KL and feature losses compare the same positions. The pruned-vocabulary teacher is used only for training. For generality and fair comparison, the reference in all reported benchmark comparisons is the original Qwen3.5 model with its original tokenizer, not the pruned-vocabulary distillation teacher. The 0.8B, 2B, and 4B labels denote the original model families. Table~\ref{tab:scale-ledger} reports exported-runtime parameter counts for Kwen and the pruned teacher, together with the original Qwen3.5 text-model sizes.

\begin{table}[htbp]\centering\small
\caption{Model parameter counts and layer composition. The teacher row reports the pruned teacher used for distillation; evaluation uses the original Qwen3.5 model. Qwen3.5 counts are text-model parameters and exclude the vision encoder. Logical persistent state is 31.125 MiB per request for 0.8B/2B and 82.25 MiB for 4B.}\label{tab:scale-ledger}
\setlength{\tabcolsep}{10pt}
\begin{tabular}{lrrr}\toprule
\textbf{Property} & \textbf{0.8B} & \textbf{2B} & \textbf{4B}\\\midrule
Qwen3.5 text parameters (B) & 0.752 & 1.882 & 4.205\\
Teacher parameters (B) & 0.612 & 1.602 & 3.855\\
Kwen parameters (B) & 0.650 & 1.664 & 4.034\\
KDA / ES-KDA layers & 18 / 6 & 18 / 6 & 24 / 8\\\bottomrule
\end{tabular}\end{table}

\subsubsection{Training Data and Hyperparameters}\label{sec:training-data}
All model scales use 5.425B unique tokens for Stage 0 mixer adaptation. The trainable mixers account for approximately 30\% of the student parameters. With most of the inherited network frozen, adaptation is restricted to these mixers. We therefore allocate a smaller data budget to this initial recovery stage.

Stage 1 uses 44.076B unique tokens across all model scales, supporting joint adaptation of the backbone and recurrent mixers once all student parameters are unfrozen.

Both training stages use instruction data drawn from the same source collection, covering general knowledge, dialogue, mathematics, coding, and reasoning in English and Chinese. The collection combines public instruction and dialogue resources, including Tulu 3, OpenOrca, Firefly, OpenHermes, and COIG-CQIA; mathematical and coding resources, including OpenMathInstruct-2, CMID, NuminaMath-CoT, and CodeFeedback; and scientific and domain-specific question-answering resources, including OpenScienceReasoning-2, OpenScience-Chinese-Reasoning-SFT, CMB, CMExam, and MedMCQA. It also incorporates reading, logical reasoning, summarization, and translation examples from sources such as RACE, LogiQA 2.0, ReClor, BillSum, MultiUN, and WMT19. The data include curated instruction examples and model-generated responses. Some responses were regenerated and cleaned to ensure data quality.

Table~\ref{tab:training} summarizes the 2B/4B training settings. Stage 0 assigns a larger learning rate to ES-KDA. Stage 1 uses a uniform learning rate of $10^{-5}$ and AdamW with $(\beta_1,\beta_2)=(0.9,0.95)$, $\epsilon=10^{-8}$, weight decay 0.1, and gradient clipping at 1.0. Packing preserves document boundaries, and CE supervision follows each example's target mask. The 0.8B ablation settings are given in Section~\ref{sec:ablations}.

\begin{table}[htbp]\centering\small
\caption{Training hyperparameters for Kwen 2B and 4B. Batch sizes count packed sequences per optimizer update.}\label{tab:training}
\setlength{\tabcolsep}{5pt}\renewcommand{\arraystretch}{1.13}
\begin{tabularx}{\linewidth}{@{}>{\raggedright\arraybackslash}p{.38\linewidth}*{2}{>{\centering\arraybackslash}X}@{}}\toprule
\textbf{Setting} & \textbf{Kwen 2B} & \textbf{Kwen 4B}\\\midrule
\multicolumn{3}{@{}l}{\textbf{Stage 0: mixer adaptation}}\\\addlinespace[2pt]
Objective & CE + KL + feature & CE + KL + feature\\
Maximum packed length & 128K & 128K\\
Global batch & 16 & 16\\
Ordinary / ES-KDA peak LR & $10^{-5}$ / $4\!\times\!10^{-4}$ & $10^{-5}$ / $4\!\times\!10^{-4}$\\
Warmup steps & 200 & 200\\
Cosine end / peak LR & 0.25 & 0.25\\
Training length & 2 epochs & 2 epochs\\\midrule
\multicolumn{3}{@{}l}{\textbf{Stage 1: full-model adaptation}}\\\addlinespace[2pt]
Objective & CE or CE+KL & CE\\
Maximum packed length & 128K & 128K\\
Global batch & 32 & 48\\
Learning rate & $10^{-5}$ & $10^{-5}$\\
Warmup steps & 200 & 150\\
Schedule after warmup & Constant & Constant\\
Training length & 2 epochs & 2 epochs\\\bottomrule
\end{tabularx}
\vspace{4pt}
\begin{minipage}{\linewidth}\footnotesize
KL uses temperature 2 and unit weight when enabled.
\end{minipage}
\end{table}

\subsubsection{Capability Evaluation}
The capability suite covers general English and Chinese knowledge, scientific and multi-step reasoning, mathematics, coding, and instruction following. It includes LiveCodeBench v6~\cite{lcb} for coding and IMO-AnswerBench~\cite{imo} for mathematical reasoning. We report the common tasks for each scale where the corresponding checkpoint and evaluation are available, with think and no-think generation evaluated separately. The think-mode comparison uses the thirteen tasks listed in Table~\ref{tab:cap-main}. No-think and additional task results are given in Appendix~\ref{app:capability}. Figure~\ref{fig:overview} compares Qwen3.5 and Kwen at 2B and 4B.

Unless a benchmark specifies otherwise, capability evaluation uses temperature $t=0.7$ and repetition penalty $rp=1.1$. Think-mode generation has a maximum output budget of 32K tokens, while no-think generation has an 8K-token budget. This non-greedy decoding setting avoids the repetitive loops that can arise under greedy generation and keeps evaluation cost bounded.

\subsubsection{Long-Context Evaluation}
Long-context capability is evaluated with the standard RULER test-set construction over increasing input lengths through 128K. We report six Needle-in-a-Haystack (NIAH) tasks separately: the three Single NIAH variants (S-NIAH-1, S-NIAH-2, and S-NIAH-3), Multi-key NIAH (MK-NIAH), Multi-value NIAH (MV-NIAH), and Multi-query NIAH (MQ-NIAH), together with variable tracing (VT), common-word extraction (CWE), and frequent-word extraction (FWE), so that retrieval and task-specific degradation remain visible. We include the original Qwen3.5 teacher and a same-weight SWA+sink variant as references. In our measurements, SWA+sink uses a 4K-token attention budget, consisting of four prefix sink tokens and the most recent 4,092 tokens. It replaces the unbounded attention history without retraining~\cite{swa_sink} and therefore provides a direct deployment-oriented comparison for Kwen's bounded recurrent state. The comparisons then include Kwen Stage 1 CE, with Stage 0 additionally reported at 4B. A strict exact-match probe at controlled answer distances is reported separately. The full task-by-length results and exact-match cells are provided in Appendix~\ref{app:recall}.

The retrieval and exact-match evaluations use the converted students and same-scale Qwen3.5 controls. Runtime and evaluation records are provided in Appendix~\ref{app:recall}.

\subsection{Capability Recovery}
The converted students recover knowledge, mathematics, and short-form code generation, while reasoning-intensive and instruction-following tasks remain harder to transfer. Table~\ref{tab:cap-main} reports the think-mode comparison at 2B and 4B, and Stage 1 CE improves most shared tasks over Stage 0. Figure~\ref{fig:overview} presents a compact Qwen3.5/Kwen comparison at both scales; Figure~\ref{fig:retention} summarizes retention relative to the teacher. No-think and additional task results are in Appendix~\ref{app:capability}.

\begin{table}[htbp]\centering\small
\caption{Primary think-mode capability results (\%). Each scale compares its Qwen3.5 teacher, Stage 0 student, and Stage 1 CE student.}\label{tab:cap-main}
\setlength{\tabcolsep}{4.5pt}\renewcommand{\arraystretch}{1.08}
\begin{tabular}{lrrr|rrr}\toprule
\textbf{Task} & \multicolumn{3}{c|}{\textbf{2B}} & \multicolumn{3}{c}{\textbf{4B}}\\
 & Teacher & Stage 0 & Stage 1 CE & Teacher & Stage 0 & Stage 1 CE\\\midrule
\multicolumn{7}{l}{\itshape General and Chinese knowledge}\\
MMLU-Pro & 66.83 & 33.74 & 52.52 & 79.57 & 69.47 & 75.07\\
MMLU-Redux & 79.75 & 63.37 & 71.67 & 88.47 & 85.77 & 85.91\\
C-Eval & 75.23 & 52.63 & 62.69 & 83.97 & 79.11 & 77.47\\
CMMLU & 71.52 & 50.93 & 65.52 & 84.84 & 79.42 & 78.47\\
\midrule
\multicolumn{7}{l}{\itshape Scientific and multi-step reasoning}\\
GPQA-Diamond & 55.05 & 24.24 & 36.87 & 78.28 & 57.07 & 57.07\\
BBH & 84.88 & 34.30 & 64.91 & 92.15 & 67.69 & 82.55\\
\midrule
\multicolumn{7}{l}{\itshape Code}\\
HumanEval & 53.66 & 33.54 & 57.93 & 87.80 & 80.49 & 89.02\\
MBPP & 33.60 & 16.20 & 41.00 & 66.60 & 58.20 & 67.80\\
LCB-v6 & 20.66 & 5.12 & 17.54 & 71.47 & 34.69 & 41.33\\
\midrule
\multicolumn{7}{l}{\itshape Mathematics}\\
MATH-500 & 69.80 & 36.00 & 75.20 & 96.00 & 77.80 & 92.20\\
GSM8K & 82.87 & 55.50 & 88.48 & 95.68 & 90.52 & 94.84\\
IMO-AnswerBench & 1.75 & 0.25 & 3.75 & 24.00 & 5.25 & 19.25\\
\midrule
\multicolumn{7}{l}{\itshape Instruction following}\\
IFEval & 82.62 & 45.10 & 52.13 & 87.25 & 75.23 & 73.57\\
\bottomrule\end{tabular}
\end{table}

Transfer varies by task. Kwen 4B is close to its teacher on HumanEval and MBPP and on most arithmetic tasks. LCB-v6 and GPQA-Diamond remain the main gaps, at 41.33\% versus 71.47\% and 57.07\% versus 78.28\%, respectively. Figure~\ref{fig:retention} shows that 4B keeps 92--97\% on knowledge tasks and stays near or above teacher parity on HumanEval and MBPP, while LCB-v6 and GPQA-Diamond retain only 58\% and 73\%. At 2B, IFEval retains 63\%, whereas HumanEval, MBPP, MATH-500, and GSM8K exceed the teacher. These results suggest that code reasoning and scientific reasoning are harder to transfer than code generation, rather than a uniform loss of coding ability. Stage 1 improves most shared tasks over Stage 0, while knowledge and instruction-following changes remain mixed: CMMLU rises from 50.93\% to 65.52\% at 2B but falls from 79.42\% to 78.47\% at 4B, and IFEval also declines at 4B. Section~\ref{sec:ablations} examines how initialization, training objectives, and state capacity affect this recovery.
\begin{figure}[htbp]
\centering
\includegraphics[width=\linewidth]{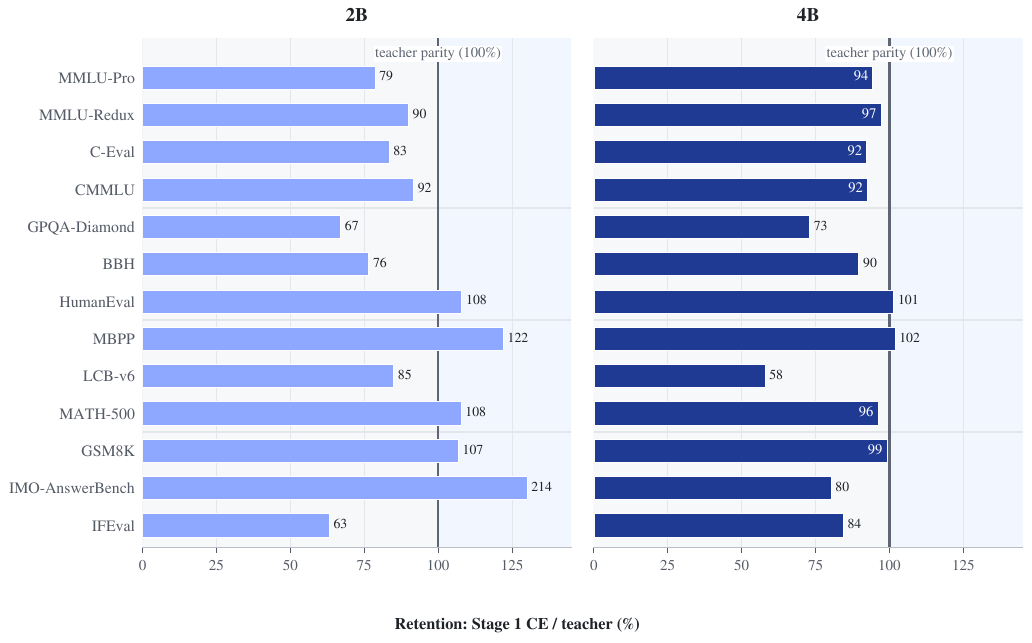}
\caption{Capability retention after conversion (\%). Retention is Stage 1 CE divided by the teacher score. 100\% marks teacher parity. Tasks are grouped as in Table~\ref{tab:cap-main}. IMO-AnswerBench 2B retention is 214\% because the teacher scores only 1.75\%. Its bar is clipped at 130\% and labeled 214.}
\label{fig:retention}
\end{figure}

\subsection{Long-context Recall}
\begin{figure}[htbp]
\centering
\includegraphics[width=\linewidth]{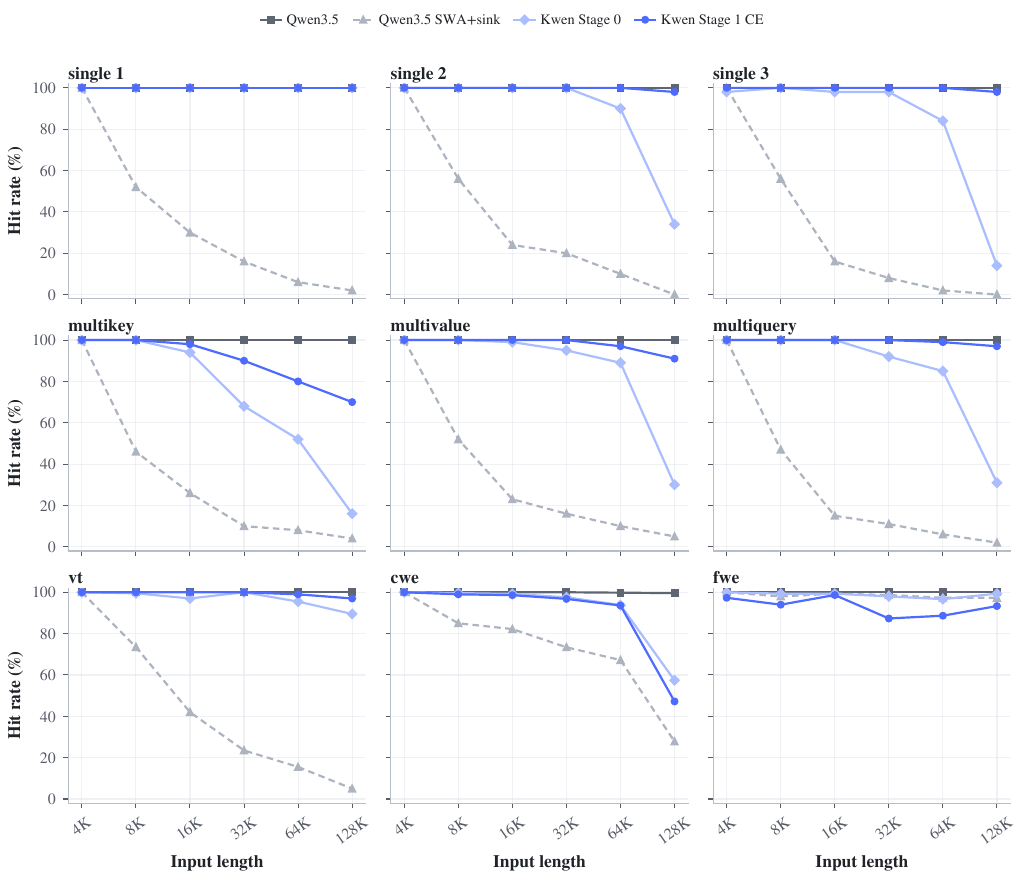}
\caption{Task-level retrieval scores on the standard RULER construction. Panels show S-NIAH-1/2/3, MK-NIAH, MV-NIAH, MQ-NIAH, VT, CWE, and FWE. Curves compare the Qwen3.5-4B teacher, its SWA+sink control, Kwen Stage 0, and Kwen Stage 1 CE.}
\label{fig:niah}
\end{figure}

\paragraph{Retrieval across input lengths.}
Across the nine RULER tasks and six input lengths from 4K to 128K, Kwen 4B averages 96.5\%. Performance remains strong at the 128K endpoint: 98.0\% on each of S-NIAH-2 and S-NIAH-3, 70.0\% on MK-NIAH, 91.0\% on MV-NIAH, and 97.0\% on MQ-NIAH. Table~\ref{tab:niah} reports the full 128K task profile, and Figure~\ref{fig:niah} traces each task as context grows. The original Qwen3.5 teacher and the fixed-cache SWA+sink control provide same-scale references throughout.
\begin{table}[htbp]
\centering
\small
\caption{RULER scores at 128K input length (\%). The table reports each task separately.}
\label{tab:niah}
\setlength{\tabcolsep}{6pt}
\begin{tabular}{lrrrr}\toprule
\textbf{Task} & \textbf{Qwen3.5} & \textbf{Qwen3.5 SWA+sink} & \textbf{Kwen Stage 0} & \textbf{Kwen Stage 1 CE}\\\midrule
S-NIAH-1 & 100.00 & 2.00 & 100.00 & 100.00\\
S-NIAH-2 & 100.00 & 0.00 & 34.00 & 98.00\\
S-NIAH-3 & 100.00 & 0.00 & 14.00 & 98.00\\
MK-NIAH & 100.00 & 4.00 & 16.00 & 70.00\\
MV-NIAH & 100.00 & 5.00 & 30.00 & 91.00\\
MQ-NIAH & 100.00 & 2.00 & 31.00 & 97.00\\
VT & 100.00 & 5.00 & 89.50 & 97.00\\
CWE & 99.60 & 27.80 & 57.40 & 47.20\\
FWE & 100.00 & 97.33 & 99.33 & 93.33\\
\bottomrule\end{tabular}

\end{table}

The task profile becomes more uneven when retrieval requires combining or interpreting information. These results distinguish strong S-NIAH performance from the harder demands of MK-NIAH and contextual reasoning.

\Needspace{7\baselineskip}
\paragraph{Exact match at controlled distances.}
Table~\ref{tab:exact128} reports strict exact match at 128K input length for answer-to-prompt distances of 0.5K, 2K, and 6K. Across the full probe (Table~\ref{tab:exactfull}), Kwen 4B Stage 1 CE achieves 98.5\% strict exact match averaged over the 8K, 32K, and 128K cells (97.2\% at 128K), with essay-background scores of 92\%, 98\%, and 94\% at the three distances.

\begin{table}[htbp]\centering\small
\caption{Strict exact match at 128K input length (\%). The three columns vary the answer-to-prompt distance.}\label{tab:exact128}
\setlength{\tabcolsep}{7pt}
\begin{tabular}{llrrr}\toprule
\textbf{Model} & \textbf{Background} & \textbf{0.5K} & \textbf{2K} & \textbf{6K}\\\midrule
Qwen3.5-4B & repeat & 100 & 100 & 100\\
Qwen3.5-4B & essay & 100 & 99 & 100\\
Qwen3.5-4B SWA+sink & repeat & 100 & 100 & 0\\
Qwen3.5-4B SWA+sink & essay & 100 & 99 & 0\\
Kwen 4B Stage 0 & repeat & 99 & 99 & 99\\
Kwen 4B Stage 0 & essay & 67 & 53 & 51\\
Kwen 4B Stage 1 CE & repeat & 99 & 100 & 100\\
Kwen 4B Stage 1 CE & essay & 92 & 98 & 94\\
\bottomrule\end{tabular}
\end{table}

The SWA+sink control performs well when the answer remains inside its local attention window: it reaches 100\% on repeated background and 99\% on essay background at 2K. Once the answer-to-prompt distance exceeds that window, it cannot access the corresponding cached tokens and its exact match falls to 0\% at 6K. Kwen instead compresses history into recurrent memory, giving more stable recall across positions: its essay-background score remains 92--98\% from 0.5K to 6K, and its 6K scores are 100\% on repeated background and 94\% on essay background. Appendix~\ref{app:recall} reports the complete distance and input-length results.

\subsection{Training Ablations}\label{sec:ablations}
\subsubsection{Initialization, supervision, and state capacity}
Table~\ref{tab:stage0} compares the Stage 0 design choices under the controlled 0.8B setting. The untrained GDN-to-KDA conversion retains attention and scores within 1.28 points of Qwen3.5-0.8B. Replacing attention introduces the larger recovery problem: compatible projection initialization, output supervision, and expanded recurrent state each improve the trained all-recurrent student.

The instruction-only baseline uses 5.425B tokens and a maximum packed length of 64K. Ordinary KDA and ES-KDA use peak learning rates of $10^{-5}$ and $4\!\times\!10^{-4}$, respectively, with 20 warmup steps followed by cosine decay to half the peak rate. The additional-pretraining data ablation uses an extra 5.5B tokens of pretraining data.

\begin{table}[htbp]\centering\scriptsize
\caption{Conversion and Stage 0 ablations at 0.8B (\%). Loss variants use the standard Kwen architecture. Structure, initialization, and data variants use CE+KL+feature. The instruction-data-only row repeats the CE+KL+feature result.}\label{tab:stage0}
\setlength{\tabcolsep}{2pt}
\resizebox{\linewidth}{!}{\begin{tabular}{lrrrrrrrrrrrr}\toprule
\textbf{Configuration} & \rotatebox{65}{ARC\_E} & \rotatebox{65}{ARC\_C} & \rotatebox{65}{WinoGrande} & \rotatebox{65}{MMLU-Pro} & \rotatebox{65}{MMLU-Redux} & \rotatebox{65}{C-Eval} & \rotatebox{65}{CMMLU} & \rotatebox{65}{GPQA-Diamond} & \rotatebox{65}{IFEval} & \rotatebox{65}{GSM8K} & \rotatebox{65}{BBH} & \rotatebox{65}{\textbf{Mean}}\\\midrule
\multicolumn{13}{l}{\itshape Reference}\\
Qwen3.5-0.8B & 91.84 & 82.51 & 56.12 & 45.75 & 62.89 & 53.10 & 53.70 & 32.83 & 55.45 & 36.24 & 59.30 & 57.25\\
\midrule
\multicolumn{13}{l}{\itshape Untrained conversion}\\
GDN-to-KDA; attention retained (G0) & 91.37 & 81.57 & 57.46 & 45.02 & 62.89 & 46.35 & 50.41 & 29.29 & 55.45 & 36.77 & 59.10 & 55.97\\
\midrule
\multicolumn{13}{l}{\itshape Loss comparison: standard Kwen architecture}\\
Feature only & 80.77 & 68.52 & 45.62 & 15.01 & 43.09 & 33.97 & 34.87 & 15.15 & 20.15 & 1.06 & 22.18 & 34.58\\
CE+KL & 84.09 & 73.38 & 51.46 & 23.55 & 49.86 & 36.94 & 40.61 & 18.69 & 28.10 & 21.38 & 26.84 & 41.35\\
CE+KL+feature & 83.96 & 71.25 & 52.25 & 23.01 & 50.49 & 37.03 & 41.59 & 18.18 & 31.24 & 22.44 & 27.25 & 41.70\\
\midrule
\multicolumn{13}{l}{\itshape Structure and initialization: CE+KL+feature}\\
No value residual & 84.64 & 70.14 & 51.70 & 22.76 & 49.93 & 37.43 & 40.53 & 14.65 & 28.65 & 21.53 & 26.06 & 40.73\\
Uniform KDA state capacity & 83.16 & 71.42 & 51.85 & 22.15 & 47.98 & 35.93 & 39.36 & 18.69 & 31.24 & 16.83 & 24.62 & 40.29\\
Native GDN with ES-KDA & 82.58 & 69.45 & 52.25 & 23.26 & 48.60 & 38.14 & 40.00 & 20.71 & 31.24 & 21.38 & 27.51 & 41.37\\
Random ES-KDA projections (I1) & 55.01 & 44.88 & 35.52 & 11.79 & 31.02 & 28.56 & 27.91 & 12.12 & 12.38 & 1.97 & 14.84 & 25.09\\
\midrule
\multicolumn{13}{l}{\itshape Additional pretraining data: CE+KL+feature}\\
Instruction data only & 83.96 & 71.25 & 52.25 & 23.01 & 50.49 & 37.03 & 41.59 & 18.18 & 31.24 & 22.44 & 27.25 & 41.70\\
Instruction + pretraining data & 84.05 & 71.25 & 50.83 & 22.39 & 50.74 & 38.96 & 41.11 & 16.67 & 33.27 & 21.68 & 27.01 & 41.63\\
\bottomrule\end{tabular}
}
\end{table}

\paragraph{Untrained conversion.}
Replacing GDN with KDA while retaining full attention (G0) gives a mean of 55.97, compared with 57.25 for Qwen3.5-0.8B. MMLU-Redux and IFEval remain unchanged, while the largest decrease occurs on C-Eval. This result supports transferring the teacher's recurrent components through compatible initialization, providing a starting point for converting the remaining attention layers.

\paragraph{Training objectives.}
With the standard Kwen architecture, CE+KL reaches a mean of 41.35 compared with 34.58 under feature-only supervision. The improvement spans most tasks, including GSM8K (1.06 to 21.38) and MMLU-Pro (15.01 to 23.55), showing that output supervision is important for capability recovery. Combining CE+KL with feature alignment further raises the mean to 41.70. The additional gains are most visible on IFEval (28.10 to 31.24), although some tasks decline. These results motivate using output supervision together with feature alignment during mixer adaptation.

\paragraph{Structure and initialization.}
All structural and initialization variants use CE+KL+feature. Removing the value residual lowers the mean from 41.70 to 40.73, with decreases on GPQA-Diamond and IFEval. Using uniform KDA state capacity lowers it to 40.29, including a GSM8K decrease from 22.44 to 16.83. This variant changes the ES-KDA state from $8\times256\times256$ to $16\times128\times128$, reducing the number of state elements by half. The comparison reflects both state geometry and capacity. Native GDN with ES-KDA reaches 41.37 and shows mixed task-level changes, indicating that the larger recovery differences arise elsewhere in the design.

\begin{figure}[htbp]
\centering
\includegraphics[width=\linewidth]{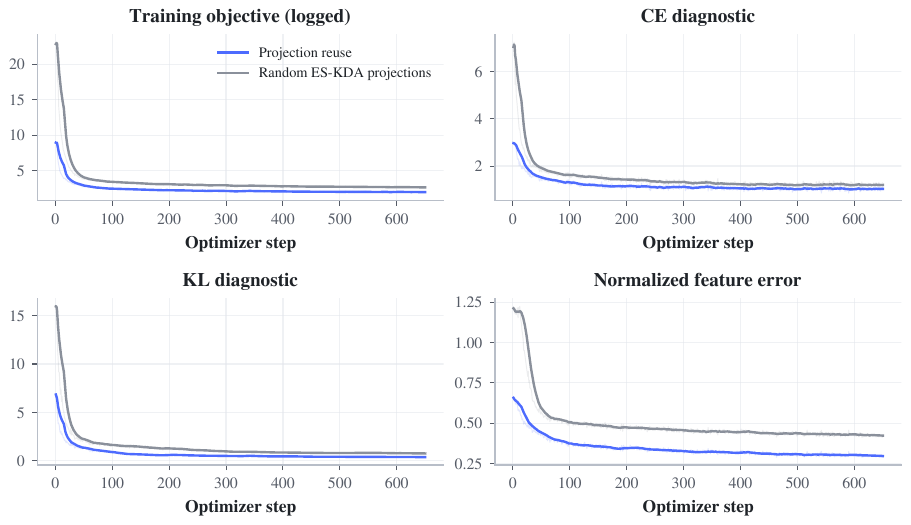}
\caption{Stage 0 training losses at 0.8B with reused or random ES-KDA projections. Both runs use CE+KL+feature. Bold curves show smoothed losses.}
\label{fig:initialization}
\end{figure}

Projection reuse has the largest effect among these variants. Random ES-KDA projections (I1) lower the mean to 25.09 and reduce every task score relative to the standard initialization. MMLU-Redux falls from 50.49 to 31.02, and GSM8K from 22.44 to 1.97. Figure~\ref{fig:initialization} shows that projection reuse also produces a lower initial loss and a stronger optimization trajectory under the same training budget. Together, these results support reusing the teacher's attention projections when initializing ES-KDA.

\paragraph{Additional pretraining data.}
Adding 5.5B tokens of pretraining data changes the mean only from 41.70 to 41.63. C-Eval and IFEval improve, while GPQA-Diamond, GSM8K, and WinoGrande decline. The extra data therefore redistributes task performance without a substantial average change in this frozen-backbone recovery stage. This supports using instruction data for Stage 0 and allocating the larger adaptation budget to full-model training in Stage 1.

\subsubsection{Stage 1 objective trade-offs}
We compare CE and CE+KL to examine how continued teacher-distribution supervision changes the balance of recovered capabilities. Because benchmark difficulty has to match model scale, the two evaluations use different suites: at 0.8B, code and complex reasoning benchmarks are too hard to separate the two recipes reliably, so the comparison emphasizes knowledge, instruction following, and reasoning tasks that remain discriminative at this scale. At 2B, the harder suite becomes informative.

The controlled 0.8B branches start from the same Stage 0 model and use the same instruction data and training schedule. Both use 128K packed sequences and a learning rate of $10^{-5}$, with warmup followed by a constant schedule.

\begin{table}[htbp]
\centering
\small
\caption{Kwen 0.8B Stage 1 objective comparison (\%). $\Delta$ is CE+KL minus CE.}
\label{tab:stage1}
\setlength{\tabcolsep}{10pt}
\begin{tabular}{lrrr}\toprule
\textbf{Task} & \textbf{CE} & \textbf{CE+KL} & \textbf{$\Delta$ (pp)}\\\midrule
ARC\_E & 81.86 & 86.95 & +5.09\\
ARC\_C & 68.00 & 74.74 & +6.74\\
WinoGrande & 51.85 & 54.38 & +2.53\\
MMLU-Pro & 24.58 & 27.47 & +2.89\\
MMLU-Redux & 47.84 & 52.96 & +5.12\\
C-Eval & 43.00 & 42.48 & -0.52\\
CMMLU & 42.37 & 43.27 & +0.90\\
IFEval & 32.16 & 34.38 & +2.22\\
GSM8K & 46.10 & 38.36 & -7.73\\
\bottomrule\end{tabular}

\end{table}

Table~\ref{tab:stage1} shows task-dependent trade-offs. CE+KL scores higher on ARC-E, ARC-C, MMLU-Redux, and IFEval, while CE scores higher on C-Eval and GSM8K. The clearest reversal occurs on GSM8K, where CE reaches 46.10 compared with 38.36 for CE+KL. The two objectives therefore preserve different task profiles rather than one dominating uniformly.

Table~\ref{tab:stage1-2b} reports the 2B comparison on the thirteen tasks of Table~\ref{tab:cap-main}. CE+KL is higher on most knowledge, science-reasoning, and instruction-following tasks, with the largest gains on GPQA-Diamond (+5.05), IFEval (+4.99), MMLU-Pro (+4.69), and MMLU-Redux (+4.24). CE is higher on code generation and arithmetic, with the largest gaps on GSM8K (-5.92) and MATH-500 (-4.20). LCB-v6 slightly favors CE+KL (+1.13), BBH slightly favors CE (-1.66), and CMMLU (+0.01) and IMO-AnswerBench (+0.50) are essentially tied. Broadly, CE+KL preserves knowledge and instruction following more strongly, while CE preserves code generation and arithmetic. We therefore keep CE as the main Stage 1 recipe while treating CE+KL as an alternative with a different capability profile. The 4B model follows the same CE setting.

\begin{table}[htbp]
\centering
\small
\caption{Kwen 2B Stage 1 objective comparison (\%). $\Delta$ is CE+KL minus CE. Positive values favor CE+KL. Qwen3.5 and CE columns repeat Table~\ref{tab:cap-main}. All thirteen tasks were evaluated under both recipes.}
\label{tab:stage1-2b}
\setlength{\tabcolsep}{6pt}
\begin{tabular}{lrrrr}\toprule
\textbf{Task} & \textbf{Qwen3.5-2B} & \textbf{2B CE} & \textbf{2B CE+KL} & \textbf{$\Delta$ (pp)}\\\midrule
\multicolumn{5}{l}{\itshape General and Chinese knowledge}\\
MMLU-Pro & 66.83 & 52.52 & 57.21 & +4.69\\
MMLU-Redux & 79.75 & 71.67 & 75.91 & +4.24\\
C-Eval & 75.23 & 62.69 & 65.19 & +2.50\\
CMMLU & 71.52 & 65.52 & 65.53 & +0.01\\
\midrule
\multicolumn{5}{l}{\itshape Scientific and multi-step reasoning}\\
GPQA-Diamond & 55.05 & 36.87 & 41.92 & +5.05\\
BBH & 84.88 & 64.91 & 63.25 & -1.66\\
\midrule
\multicolumn{5}{l}{\itshape Code}\\
HumanEval & 53.66 & 57.93 & 54.88 & -3.05\\
MBPP & 33.60 & 41.00 & 38.40 & -2.60\\
LCB-v6 & 20.66 & 17.54 & 18.67 & +1.13\\
\midrule
\multicolumn{5}{l}{\itshape Mathematics}\\
MATH-500 & 69.80 & 75.20 & 71.00 & -4.20\\
GSM8K & 82.87 & 88.48 & 82.56 & -5.92\\
IMO-AnswerBench & 1.75 & 3.75 & 4.25 & +0.50\\
\midrule
\multicolumn{5}{l}{\itshape Instruction following}\\
IFEval & 82.62 & 52.13 & 57.12 & +4.99\\
\bottomrule\end{tabular}

\end{table}
\FloatBarrier

We specifically analyzed truncation and thinking-closure behavior on the 0.8B GSM8K comparison. CE has a 4.32\% truncation rate compared with 33.06\% for CE+KL. Unclosed thinking occurs in 4.17\% and 27.67\% of outputs, respectively. The lower CE+KL GSM8K score accompanies more output-budget exhaustion, suggesting that continued teacher supervision also affects how the student uses its generation budget. Objective choice therefore involves both task accuracy and generation behavior.

\subsection{Inference Latency and Memory}\label{sec:deployment}
We compare exported Kwen and Qwen3.5 instruction-model runtimes at nominal 0.8B, 2B, and 4B scales.

GPU tests use RTX 4090, BF16 weights, and FP32 recurrent states, with Kwen and Qwen3.5 deployed on vLLM~\cite{vllm}. We measure end-to-end (E2E) latency over input lengths from 2K to 128K at batch one, generating 128 output tokens per request. We also report time to first token (TTFT), which includes scheduling and prefill, and time per output token (TPOT) for subsequent generation. Reported latencies are medians of repeated measurements. The time ratio is $t_{\rm Qwen}/t_{\rm Kwen}$, so values above one favor Kwen. Aggregate ratios use the geometric mean across workloads.

\subsubsection{GPU latency}
Both Kwen and Qwen3.5 use packed gate/up feed-forward projections, fused recurrent decoding, and CUDA graphs. Kwen additionally uses cuBLAS prefill linears and batched recurrent-state transfers, while Qwen3.5 uses tuned GDN decode kernels and FlashInfer full attention. Prefill chunk sizes, scheduling, and compilation settings are calibrated for the respective runtimes. Table~\ref{tab:gpu-summary} reports the resulting batch-one E2E times and their ratios across input lengths.

\begin{table}[htbp]
\centering
\small
\caption{GPU E2E latency after runtime optimization at batch one, generating 128 output tokens. Ratios above one favor Kwen.}
\label{tab:gpu-summary}
\setlength{\tabcolsep}{6pt}
\begin{tabular}{llrrr}\toprule
\textbf{Scale} & \textbf{Input} & \textbf{Qwen3.5 (s)} & \textbf{Kwen (s)} & \textbf{Qwen/Kwen}\\\midrule
0.8B & 2K & 0.299 & 0.352 & 0.851\\
0.8B & 8K & 0.373 & 0.429 & 0.868\\
0.8B & 32K & 0.844 & 0.809 & 1.043\\
0.8B & 64K & 1.772 & 1.311 & 1.352\\
0.8B & 128K & 4.684 & 2.323 & 2.017\\
2B & 2K & 0.572 & 0.637 & 0.897\\
2B & 8K & 0.739 & 0.804 & 0.919\\
2B & 32K & 1.504 & 1.489 & 1.010\\
2B & 64K & 2.826 & 2.391 & 1.182\\
2B & 128K & 6.571 & 4.229 & 1.554\\
4B & 2K & 1.293 & 1.440 & 0.898\\
4B & 8K & 1.682 & 1.859 & 0.904\\
4B & 32K & 3.647 & 3.526 & 1.034\\
4B & 64K & 7.074 & 5.734 & 1.234\\
4B & 128K & 16.846 & 10.226 & 1.647\\
\bottomrule\end{tabular}

\end{table}

Kwen's latency advantage emerges as the context grows. At 2K, Kwen 2B takes 0.637 s compared with 0.572 s for Qwen3.5. At 128K, it takes 4.229 s compared with 6.571 s, a 1.554$\times$ speedup. The optimized 4B pair shows the same trend, reaching a 1.647$\times$ ratio at 128K. These results show the benefit of recurrent computation on long inputs alongside its short-input latency trade-off.

\begin{table}[htbp]
\centering
\small
\caption{Optimized GPU TTFT and TPOT at batch one (ms). Ratios are Qwen3.5/Kwen.}
\label{tab:gpu-latency-breakdown}
\setlength{\tabcolsep}{4pt}
\begin{tabular}{llrrrrrr}\toprule
\textbf{Scale} & \textbf{Input} & \multicolumn{3}{c}{\textbf{TTFT (ms)}} & \multicolumn{3}{c}{\textbf{TPOT (ms)}}\\
 & & Qwen3.5 & Kwen & Ratio & Qwen3.5 & Kwen & Ratio\\\midrule
0.8B & 2K & 38.78 & 47.21 & 0.821 & 2.05 & 2.40 & 0.853\\
0.8B & 8K & 104.32 & 123.83 & 0.842 & 2.11 & 2.40 & 0.878\\
0.8B & 32K & 535.29 & 502.94 & 1.064 & 2.43 & 2.41 & 1.009\\
0.8B & 64K & 1410.42 & 1004.96 & 1.403 & 2.85 & 2.41 & 1.182\\
0.8B & 128K & 4214.13 & 2016.70 & 2.090 & 3.70 & 2.41 & 1.537\\
2B & 2K & 49.89 & 55.58 & 0.898 & 4.11 & 4.58 & 0.897\\
2B & 8K & 198.88 & 222.57 & 0.894 & 4.26 & 4.58 & 0.929\\
2B & 32K & 925.91 & 906.57 & 1.021 & 4.55 & 4.58 & 0.993\\
2B & 64K & 2196.92 & 1809.42 & 1.214 & 4.96 & 4.58 & 1.082\\
2B & 128K & 5833.02 & 3646.03 & 1.600 & 5.81 & 4.58 & 1.269\\
4B & 2K & 117.45 & 133.54 & 0.880 & 9.26 & 10.28 & 0.900\\
4B & 8K & 490.83 & 553.25 & 0.887 & 9.38 & 10.28 & 0.912\\
4B & 32K & 2349.30 & 2220.33 & 1.058 & 10.21 & 10.28 & 0.993\\
4B & 64K & 5633.54 & 4427.65 & 1.272 & 11.35 & 10.28 & 1.104\\
4B & 128K & 15118.66 & 8920.11 & 1.695 & 13.60 & 10.28 & 1.322\\
\bottomrule\end{tabular}

\end{table}

The latency breakdown in Table~\ref{tab:gpu-latency-breakdown} shows how the gains arise. At 128K, Kwen 2B reduces TTFT from 5,833.0 to 3,646.0 ms and TPOT from 5.81 to 4.58 ms. Its TPOT stays approximately constant across input lengths, consistent with decoding from fixed recurrent states, while Qwen3.5 must also access growing attention history. Together with the request-memory measurements below, these results connect bounded history storage with lower long-input latency.

\begin{figure}[htbp]
\centering
\includegraphics[width=\linewidth]{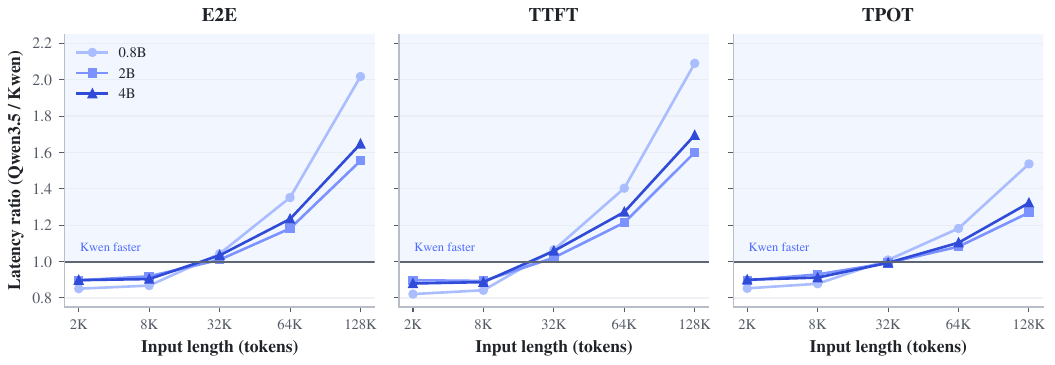}
\caption{GPU latency ratios after runtime optimization at batch one. Each request generates 128 output tokens.}
\label{fig:gpu}
\end{figure}

Figure~\ref{fig:gpu} compares the E2E, TTFT, and TPOT ratios across input lengths. The E2E and TTFT advantages grow with context length, while TPOT reflects the cost of generating each additional token.

\subsubsection{Recurrent state and GPU memory}
For FP32 recurrent matrices and BF16 convolution histories, logical persistent state is
\begin{equation}
C=4\sum_\ell H_{v,\ell}d_{k,\ell}d_{v,\ell}
 +2k\sum_\ell(c_{q,\ell}+c_{k,\ell}+c_{v,\ell})+C_{\rm counters}.
\end{equation}
Here $H_v$ is the value-head count, $d_k,d_v$ are state widths, $c_q,c_k,c_v$ are convolution channels, and $k=4$ is the history length. The coefficients four and two are bytes per FP32 and BF16 element. At 4B, recurrence uses 80 MiB and convolution history 2.25 MiB, for 82.25 MiB plus negligible counters.

\begin{figure}[htbp]
\centering
\includegraphics[width=0.67\linewidth]{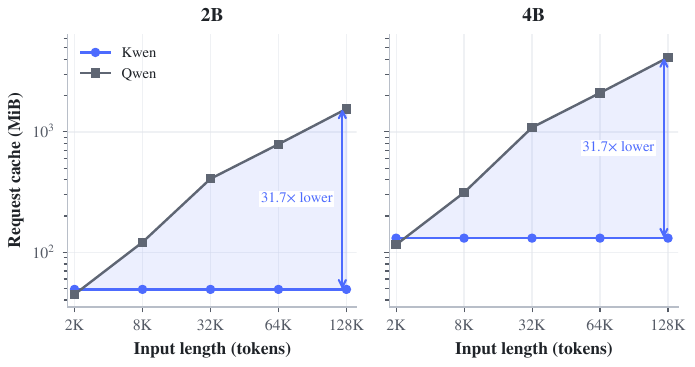}
\caption{Measured request-cache pages across input lengths (log scale) for Qwen3.5 and Kwen at 2B and 4B.}
\label{fig:cache}
\end{figure}

The runtime pads layers to common page shapes, increasing the 4B request allocation to 131 MiB. Cache probes measure live page occupancy with batch one and two generated tokens. Kwen occupancy stays constant over 2K--128K. Qwen grows from 115.5 to 4,158 MiB (Figure~\ref{fig:cache}). At 128K, Qwen3.5 uses approximately 31.74 times as much request-cache memory as Kwen. At 2K, Qwen occupies fewer pages than Kwen. The earlier SWA+sink control's approximately 177.5 MiB persistent tensors are a different, bounded-window comparison.
\begin{table}[htbp]
\centering
\small
\caption{Logical Kwen state and measured request pages (MiB). Qwen is the deployment baseline. Page occupancy includes runtime padding and alignment. It is measured separately from logical tensor capacity.}
\label{tab:cache}
\setlength{\tabcolsep}{5pt}
\begin{tabular}{llrrrr}\toprule
\textbf{Scale} & \textbf{Input} & \textbf{Kwen logical} & \textbf{Kwen pages} & \textbf{Qwen pages} & \textbf{Qwen/Kwen}\\\midrule
0.8B & 2K & 31.125 & 49.125 & 44.625 & 0.91\\
0.8B & 128K & 31.125 & 49.125 & 1555.500 & 31.66\\
2B & 2K & 31.125 & 49.125 & 44.625 & 0.91\\
2B & 128K & 31.125 & 49.125 & 1555.500 & 31.66\\
4B & 2K & 82.250 & 131.000 & 115.500 & 0.88\\
4B & 128K & 82.250 & 131.000 & 4158.000 & 31.74\\
\bottomrule\end{tabular}

\end{table}

Request-page occupancy measures the storage associated with active sequences and their histories. Total GPU allocation also includes model weights and runtime memory pools, so it is distinct from request-page occupancy.

\Needspace{8\baselineskip}
\section{Discussion and Limitations}
Direct conversion transfers an instruction model's capabilities into a different memory representation. Parameter reuse and output supervision drive recovery, while expanded states support retrieval after attention removal. The remaining gaps are most visible on difficult retrieval and reasoning tasks. Recovery is particularly limited on reasoning-intensive tasks: the student recovers less of the teacher's multi-step scientific and code reasoning than its knowledge, mathematics, or instruction-following performance. This shortfall reflects both the instruction-data mixture used in the current recipe and the absence of post-training after conversion. Compute constraints prevented further reinforcement learning (RL) and on-policy distillation (OPD) after the two-stage pipeline. We expect reasoning-focused data and post-training, including RL and OPD, to be promising directions for narrowing this gap.

The deployment measurements delimit the scope of these gains. They use batch one on a single RTX 4090 with vLLM, and the reported request cache excludes weights, activations, and workspaces, so they characterize per-request memory and runtime rather than multi-request serving throughput. At 2K inputs, Kwen 2B is slower end to end than Qwen3.5 (0.637 s versus 0.572 s), and the latency benefit appears only as history grows.

We also tested a Qwen3.8 27B teacher, a larger member of the same hybrid GDN--attention family~\cite{qwen38}. Compute allowed only 0.3 epochs of Stage 0, so this is an initial scaling check rather than a completed study. Even with this partial adaptation, the 27B student exceeds the 4B Stage 0 result on 11 of 12 shared benchmarks (Appendix~\ref{app:scale27}), indicating that the conversion recipe can benefit from scale. Full Stage 1 adaptation at 27B remains future work.

The scope of these conclusions is bounded in several ways. Our validation is centered on the Qwen3.5 family, with a partial Qwen3.8 27B Stage 0 check, so extending the recipe to other hybrid architectures and to larger completed runs remains future work. The CE+KL comparison is limited to 0.8B and 2B. Remaining gaps are most apparent on reasoning-intensive and long-distance retrieval tasks, which we see as the main targets for additional data and post-training.

\section{Conclusion}
\kwen{} converts Qwen3.5 teachers into fully recurrent language models by reusing compatible parameters and replacing explicit attention history with recurrent state. Stage 0 adapts the replacement mixers while preserving the inherited backbone, and Stage 1 adapts the full model to recover capability after the model becomes fully recurrent. Across 2B and 4B, the main CE recipe recovers broad knowledge and mathematics and preserves short-form code generation on HumanEval and MBPP, while instruction following and reasoning-intensive tasks remain more task-dependent. At 2B, the CE versus CE+KL comparison shows that the objectives preserve different capability profiles rather than yielding a universally better recipe.

The long-context results show that recurrent memory can retain retrieval ability across increasing input lengths while keeping request state bounded. Task-level RULER results and exact match at multiple answer distances characterize this behavior, and GPU measurements show lower long-input latency together with fixed request-cache usage. These results support direct conversion as a practical path toward recurrent language models and motivate further work on longer-distance retrieval and reasoning recovery.

\FloatBarrier

\clearpage\appendix
\section{Complete Capability Results}\label{app:capability}
Tables~\ref{tab:cap4n} and~\ref{tab:cap2n} give supplementary no-think capability results on the same task set used for the primary think-mode comparison. AIME results across scales and modes are reported separately in Table~\ref{tab:aime}. Think-mode results use a 32K output cap and no-think results use an 8K cap. AIME uses pass@16. Scores are percentages and retain the source precision. Kwen 4B uses CE throughout Stage 1.

\begin{table}[H]\centering\small
\caption{Supplementary Qwen3.5-4B and Kwen 4B no-think capability results.}\label{tab:cap4n}
\setlength{\tabcolsep}{7pt}\begin{tabular}{lrr}\toprule
\textbf{Task} & \textbf{Qwen3.5} & \textbf{Stage 1 CE}\\\midrule
MMLU-Pro & 76.68 & 69.61\\
MMLU-Redux & 86.86 & 84.93\\
C-Eval & 84.49 & 80.90\\
CMMLU & 82.60 & 81.28\\
GPQA-Diamond & 68.69 & 50.00\\
LCB-v6 & 45.40 & 27.49\\
HumanEval & 85.37 & 81.10\\
MBPP & 62.40 & 48.00\\
IFEval & 81.15 & 74.68\\
MATH-500 & 93.60 & 68.40\\
GSM8K & 93.71 & 92.19\\
IMO-AnswerBench & 24.00 & 19.25\\
BBH & 88.09 & 65.71\\
\bottomrule\end{tabular}
\end{table}
\begin{table}[H]\centering\small
\caption{Supplementary Qwen3.5-2B and Kwen 2B no-think capability results.}\label{tab:cap2n}
\setlength{\tabcolsep}{8pt}\begin{tabular}{lrrrr}\toprule
\textbf{Task} & \textbf{Qwen3.5} & \textbf{CE} & \textbf{CE+KL}\\\midrule
MMLU-Pro & 57.41 & 46.01 & 49.72\\
MMLU-Redux & 74.47 & 68.39 & 69.51\\
C-Eval & 65.25 & 62.13 & 58.73\\
CMMLU & 65.20 & 63.86 & 61.88\\
GPQA-Diamond & 43.94 & 28.28 & 30.30\\
LCB-v6 & 16.21 & 9.95 & 13.84\\
HumanEval & 51.83 & 50.61 & 46.34\\
MBPP & 33.80 & 16.40 & 23.20\\
IFEval & 63.77 & 54.16 & 58.60\\
MATH-500 & 77.80 & 42.80 & 66.00\\
GSM8K & 81.12 & 76.04 & 75.74\\
IMO-AnswerBench & 3.00 & 3.00 & 4.25\\
BBH & 66.67 & 57.80 & 58.83\\
\bottomrule\end{tabular}
\end{table}
\begin{table}[H]\centering\scriptsize
\caption{AIME results of Qwen3.5 and Kwen across scales and generation modes (\%).}\label{tab:aime}
\setlength{\tabcolsep}{5pt}\begin{tabular}{lllrrr}\toprule
\textbf{Dataset} & \textbf{Scale} & \textbf{Mode} & \textbf{Qwen3.5} & \textbf{CE} & \textbf{CE+KL}\\\midrule
AIME-2025 & 2B & think & 20.00 & 20.00 & 20.00\\
AIME-2026 & 2B & think & 20.00 & 20.00 & 23.33\\
AIME-2025 & 2B & no-think & 26.67 & 26.67 & 16.67\\
AIME-2026 & 2B & no-think & 26.67 & 20.00 & 20.00\\
AIME-2025 & 4B & think & 66.67 & 53.33 & ---\\
AIME-2026 & 4B & think & 76.67 & 66.67 & ---\\
AIME-2025 & 4B & no-think & 63.33 & 50.00 & ---\\
AIME-2026 & 4B & no-think & 70.00 & 60.00 & ---\\
\bottomrule\end{tabular}
\end{table}

\section{27B Scaling Check}\label{app:scale27}
The 27B experiment converts a Qwen3.8 teacher, which shares the same hybrid GDN--attention architecture as Qwen3.5, and evaluates the Kwen student after Stage 0. Both columns use think-mode generation with a 32K output budget. Because of compute constraints, we report only the capabilities of the Stage 0 model after 0.3 epochs of training.
\begin{table}[H]\centering\small
\caption{Qwen3.8 27B teacher and Kwen Stage 0 capability results (\%).}\label{tab:cap27}
\setlength{\tabcolsep}{7pt}
\begin{tabular}{lrr}\toprule
\textbf{Dataset} & \textbf{Qwen3.8 27B} & \textbf{Kwen Stage 0}\\\midrule
MMLU-Pro & 83.50 & 71.53\\
MMLU-Redux & 91.35 & 88.61\\
C-Eval & 84.54 & 83.42\\
CMMLU & 88.09 & 84.09\\
GPQA-Diamond & 82.83 & 52.02\\
LCB-v6 & 68.53 & 40.85\\
HumanEval & 99.39 & 94.51\\
MBPP & 95.80 & 76.60\\
IFEval & 93.72 & 78.56\\
MATH-500 & 96.00 & 78.40\\
GSM8K & 96.29 & 93.78\\
BBH & 94.11 & 73.14\\
\bottomrule\end{tabular}
\end{table}

\section{Long-Context Results and Scoring}\label{app:recall}
All RULER scores use reference-substring hit fractions. The three Single NIAH variants, S-NIAH-1, S-NIAH-2, and S-NIAH-3, use distinct standardized needle/query constructions and are shown separately so that task-specific retrieval behavior remains visible; they correspond to configurations \texttt{niah\_single\_1}, \texttt{niah\_single\_2}, and \texttt{niah\_single\_3}, respectively. MK-NIAH tests retrieval with multiple keys, while MV-NIAH and MQ-NIAH vary the values and queries. VT is variable tracing, CWE is common-word extraction, and FWE is frequent-word extraction.
\begin{table}[H]\centering\scriptsize
\caption{RULER results for 4B models at 4K--128K (\%). Qwen 4B is Qwen3.5-4B; SWA is its SWA+sink control; Stage 0 and Stage 1 CE are Kwen 4B.}\label{tab:recall4b}
\setlength{\tabcolsep}{4pt}\begin{tabular}{lrrrrrrrrr}\toprule
\textbf{Length} & \textbf{S-NIAH-1} & \textbf{S-NIAH-2} & \textbf{S-NIAH-3} & \textbf{MK-NIAH} & \textbf{MV-NIAH} & \textbf{MQ-NIAH} & \textbf{VT} & \textbf{CWE} & \textbf{FWE}\\\midrule
\multicolumn{10}{l}{\itshape Qwen 4B}\\
4K & 100.00 & 100.00 & 100.00 & 100.00 & 100.00 & 100.00 & 100.00 & 100.00 & 100.00\\
8K & 100.00 & 100.00 & 100.00 & 100.00 & 100.00 & 100.00 & 100.00 & 100.00 & 100.00\\
16K & 100.00 & 100.00 & 100.00 & 100.00 & 100.00 & 100.00 & 100.00 & 100.00 & 100.00\\
32K & 100.00 & 100.00 & 100.00 & 100.00 & 100.00 & 100.00 & 100.00 & 100.00 & 100.00\\
64K & 100.00 & 100.00 & 100.00 & 100.00 & 100.00 & 100.00 & 100.00 & 99.80 & 100.00\\
128K & 100.00 & 100.00 & 100.00 & 100.00 & 100.00 & 100.00 & 100.00 & 99.60 & 100.00\\
\midrule
\multicolumn{10}{l}{\itshape Qwen 4B SWA}\\
4K & 100.00 & 100.00 & 100.00 & 100.00 & 100.00 & 100.00 & 100.00 & 100.00 & 100.00\\
8K & 52.00 & 56.00 & 56.00 & 46.00 & 52.00 & 47.00 & 73.50 & 85.00 & 98.00\\
16K & 30.00 & 24.00 & 16.00 & 26.00 & 23.00 & 15.00 & 42.00 & 82.20 & 99.33\\
32K & 16.00 & 20.00 & 8.00 & 10.00 & 16.00 & 11.00 & 23.50 & 73.40 & 98.67\\
64K & 6.00 & 10.00 & 2.00 & 8.00 & 10.00 & 6.00 & 15.50 & 67.20 & 97.33\\
128K & 2.00 & 0.00 & 0.00 & 4.00 & 5.00 & 2.00 & 5.00 & 27.80 & 97.33\\
\midrule
\multicolumn{10}{l}{\itshape Kwen 4B Stage 0}\\
4K & 100.00 & 100.00 & 98.00 & 100.00 & 100.00 & 100.00 & 100.00 & 100.00 & 100.00\\
8K & 100.00 & 100.00 & 100.00 & 100.00 & 100.00 & 100.00 & 99.50 & 99.60 & 99.33\\
16K & 100.00 & 100.00 & 98.00 & 94.00 & 99.00 & 100.00 & 97.00 & 99.20 & 99.33\\
32K & 100.00 & 100.00 & 98.00 & 68.00 & 95.00 & 92.00 & 100.00 & 97.60 & 98.00\\
64K & 100.00 & 90.00 & 84.00 & 52.00 & 89.00 & 85.00 & 95.50 & 93.80 & 96.67\\
128K & 100.00 & 34.00 & 14.00 & 16.00 & 30.00 & 31.00 & 89.50 & 57.40 & 99.33\\
\midrule
\multicolumn{10}{l}{\itshape Kwen 4B Stage 1 CE}\\
4K & 100.00 & 100.00 & 100.00 & 100.00 & 100.00 & 100.00 & 100.00 & 100.00 & 97.33\\
8K & 100.00 & 100.00 & 100.00 & 100.00 & 100.00 & 100.00 & 100.00 & 99.00 & 94.00\\
16K & 100.00 & 100.00 & 100.00 & 98.00 & 100.00 & 100.00 & 100.00 & 98.60 & 98.67\\
32K & 100.00 & 100.00 & 100.00 & 90.00 & 100.00 & 100.00 & 100.00 & 96.80 & 87.33\\
64K & 100.00 & 100.00 & 100.00 & 80.00 & 97.00 & 99.00 & 99.00 & 93.60 & 88.67\\
128K & 100.00 & 98.00 & 98.00 & 70.00 & 91.00 & 97.00 & 97.00 & 47.20 & 93.33\\
\bottomrule\end{tabular}
\end{table}
\begin{table}[H]\centering\scriptsize
\caption{RULER results for 2B models at 4K--128K (\%). Qwen 2B is Qwen3.5-2B; SWA is its SWA+sink control; Stage 1 CE is Kwen 2B.}\label{tab:recall2b}
\setlength{\tabcolsep}{4pt}\begin{tabular}{lrrrrrrrrr}\toprule
\textbf{Length} & \textbf{S-NIAH-1} & \textbf{S-NIAH-2} & \textbf{S-NIAH-3} & \textbf{MK-NIAH} & \textbf{MV-NIAH} & \textbf{MQ-NIAH} & \textbf{VT} & \textbf{CWE} & \textbf{FWE}\\\midrule
\multicolumn{10}{l}{\itshape Qwen 2B}\\
4K & 100.00 & 100.00 & 100.00 & 100.00 & 100.00 & 100.00 & 99.00 & 99.60 & 98.67\\
8K & 100.00 & 100.00 & 100.00 & 100.00 & 100.00 & 100.00 & 100.00 & 99.80 & 99.33\\
16K & 100.00 & 100.00 & 100.00 & 100.00 & 100.00 & 100.00 & 97.50 & 99.40 & 100.00\\
32K & 100.00 & 100.00 & 100.00 & 100.00 & 100.00 & 100.00 & 98.50 & 98.80 & 100.00\\
64K & 100.00 & 100.00 & 100.00 & 100.00 & 100.00 & 100.00 & 96.00 & 98.20 & 99.33\\
128K & 100.00 & 100.00 & 100.00 & 100.00 & 100.00 & 100.00 & 93.00 & 97.20 & 98.67\\
\midrule
\multicolumn{10}{l}{\itshape Qwen 2B SWA}\\
4K & 100.00 & 100.00 & 100.00 & 100.00 & 100.00 & 100.00 & 99.00 & 98.80 & 99.33\\
8K & 52.00 & 56.00 & 56.00 & 46.00 & 52.00 & 47.00 & 9.50 & 99.80 & 100.00\\
16K & 30.00 & 24.00 & 16.00 & 26.00 & 23.00 & 15.00 & 6.00 & 99.00 & 96.67\\
32K & 16.00 & 20.00 & 8.00 & 10.00 & 16.00 & 11.00 & 8.50 & 86.20 & 99.33\\
64K & 6.00 & 10.00 & 2.00 & 8.00 & 10.00 & 6.00 & 2.00 & 41.40 & 84.00\\
128K & 2.00 & 0.00 & 0.00 & 4.00 & 5.00 & 2.00 & 2.00 & 8.20 & 79.33\\
\midrule
\multicolumn{10}{l}{\itshape Kwen 2B Stage 1 CE}\\
4K & 100.00 & 100.00 & 100.00 & 94.00 & 99.00 & 100.00 & 96.50 & 95.60 & 94.67\\
8K & 100.00 & 96.00 & 100.00 & 96.00 & 100.00 & 100.00 & 92.50 & 95.80 & 92.00\\
16K & 100.00 & 98.00 & 96.00 & 74.00 & 96.00 & 98.00 & 86.00 & 90.00 & 89.33\\
32K & 100.00 & 92.00 & 94.00 & 72.00 & 88.00 & 87.00 & 70.00 & 69.60 & 82.00\\
64K & 100.00 & 68.00 & 84.00 & 48.00 & 65.00 & 54.00 & 63.50 & 39.00 & 85.33\\
128K & 100.00 & 34.00 & 56.00 & 24.00 & 29.00 & 23.00 & 24.00 & 9.20 & 75.33\\
\bottomrule\end{tabular}
\end{table}

\Needspace{7\baselineskip}
The exact probe uses seven-, fourteen-, and twenty-eight-digit strings, grouped digits, hexadecimal strings, UUIDs, random letters, ordered and permuted English words, and Chinese word strings. Each background/distance/length cell in Table~\ref{tab:exactfull} aggregates ten samples from each of ten forms. Repeat and essay backgrounds use a repetitive source and Paul Graham essays, respectively. Shared sample indices reuse secrets across conditions. Exact-probe distances are within four tokens.
\begin{table}[H]\centering\small\caption{Strict exact match (\%) across all 4B background/distance/length cells. Distance is measured from answer end to prompt end.}\label{tab:exactfull}\setlength{\tabcolsep}{12pt}\begin{tabular}{llrrr}\toprule
\textbf{Background} & \textbf{Distance} & \textbf{8K} & \textbf{32K} & \textbf{128K}\\\midrule
\multicolumn{5}{l}{\bfseries Qwen3.5 4B full}\\
repeat & 0.5K & 100.0 & 100.0 & 100.0\\
repeat & 2K & 100.0 & 100.0 & 100.0\\
repeat & 6K & 100.0 & 100.0 & 100.0\\
essay & 0.5K & 100.0 & 100.0 & 100.0\\
essay & 2K & 100.0 & 100.0 & 99.0\\
essay & 6K & 100.0 & 100.0 & 100.0\\
\midrule
\multicolumn{5}{l}{\bfseries Qwen3.5 4B SWA}\\
repeat & 0.5K & 100.0 & 100.0 & 100.0\\
repeat & 2K & 100.0 & 100.0 & 100.0\\
repeat & 6K & 0.0 & 0.0 & 0.0\\
essay & 0.5K & 100.0 & 100.0 & 100.0\\
essay & 2K & 99.0 & 98.0 & 99.0\\
essay & 6K & 0.0 & 0.0 & 0.0\\
\midrule
\multicolumn{5}{l}{\bfseries Kwen 4B Stage 0}\\
repeat & 0.5K & 99.0 & 99.0 & 99.0\\
repeat & 2K & 100.0 & 99.0 & 99.0\\
repeat & 6K & 100.0 & 99.0 & 99.0\\
essay & 0.5K & 98.0 & 87.0 & 67.0\\
essay & 2K & 95.0 & 78.0 & 53.0\\
essay & 6K & 78.0 & 61.0 & 51.0\\
\midrule
\multicolumn{5}{l}{\bfseries Kwen 4B CE}\\
repeat & 0.5K & 100.0 & 99.0 & 99.0\\
repeat & 2K & 100.0 & 100.0 & 100.0\\
repeat & 6K & 99.0 & 100.0 & 100.0\\
essay & 0.5K & 100.0 & 100.0 & 92.0\\
essay & 2K & 98.0 & 98.0 & 98.0\\
essay & 6K & 98.0 & 98.0 & 94.0\\
\bottomrule\end{tabular}
\end{table}


\begin{thebibliography}{99}
\bibitem{based} Simran Arora, Sabri Eyuboglu, Michael Zhang, Aman Timalsina, Silas Alberti, James Zou, Atri Rudra, and Christopher Ré. \href{https://proceedings.mlr.press/v235/arora24a.html}{\emph{Simple linear attention language models balance the recall-throughput tradeoff}}. ICML 2024, pp. 1763--1840.
\bibitem{mohawk} Aviv Bick, Kevin Y. Li, Eric P. Xing, J. Zico Kolter, and Albert Gu. \href{https://proceedings.neurips.cc/paper_files/paper/2024/hash/3848fef259495bfd04d60cdc5c1b4db7-Abstract-Conference.html}{\emph{Transformers to SSMs: Distilling Quadratic Knowledge to Subquadratic Models}}. NeurIPS 2024, pp. 31788--31812.
\bibitem{llamba} Aviv Bick, Tobias Katsch, Nimit Sohoni, Arjun Desai, and Albert Gu. \href{https://arxiv.org/abs/2502.14458}{\emph{Llamba: Scaling Distilled Recurrent Models for Efficient Language Processing}}. 2025. arXiv:2502.14458.
\bibitem{retrieval_distill} Aviv Bick, Eric P. Xing, and Albert Gu. \href{https://proceedings.mlr.press/v306/bick26a.html}{\emph{Retrieval-Aware Distillation for Transformer-SSM Hybrids}}. ICML 2026, pp. 8235--8247.
\bibitem{halo} Yingfa Chen, Zhen Leng Thai, Zihan Zhou, Zhu Zhang, Xingyu Shen, Shuo Wang, Chaojun Xiao, Xu Han, and Zhiyuan Liu. \href{https://aclanthology.org/2026.emnlp-main.1946/}{\emph{Hybrid Linear Attention Done Right: Efficient Distillation and Effective Architectures for Extremely Long Contexts}}. EMNLP 2026, pp. 44268--44286.
\bibitem{flash} Tri Dao, Daniel Y. Fu, Stefano Ermon, Atri Rudra, and Christopher Ré. \href{https://proceedings.neurips.cc/paper_files/paper/2022/hash/67d57c32e20fd0a7a302cb81d36e40d5-Abstract-Conference.html}{\emph{FlashAttention: Fast and Memory-Efficient Exact Attention with IO-Awareness}}. NeurIPS 2022, pp. 16344--16359.
\bibitem{ssd} Tri Dao and Albert Gu. \href{https://proceedings.mlr.press/v235/dao24a.html}{\emph{Transformers are SSMs: Generalized Models and Efficient Algorithms Through Structured State Space Duality}}. ICML 2024, pp. 10041--10071.
\bibitem{dami} Zhangchi Feng, Harry Jiang, Yangyifei Luo, Ray Zhang, and Richong Zhang. \href{https://arxiv.org/abs/2610.41994}{\emph{DAMI: Dual-Axis Memory Initialization for Enhanced Long-Context Retrieval in Gated Linear Attention}}. 2026. arXiv:2610.41994.
\bibitem{radlads} Daniel Goldstein, Eric Alcaide, Janna Lu, and Eugene Cheah. \href{https://openreview.net/forum?id=38GehGepDd}{\emph{RADLADS: Rapid Attention Distillation to Linear Attention Decoders at Scale}}. COLM 2025.
\bibitem{mamba} Albert Gu and Tri Dao. \href{https://openreview.net/forum?id=tEYskw1VY2}{\emph{Mamba: Linear-Time Sequence Modeling with Selective State Spaces}}. COLM 2024.
\bibitem{postnas} Yuxian Gu, Qinghao Hu, Haocheng Xi, Junyu Chen, Shang Yang, Song Han, and Han Cai. \href{https://openreview.net/forum?id=WZQXaTNYEB}{\emph{Jet-Nemotron: Efficient Language Model with Post Neural Architecture Search}}. NeurIPS 2025, pp. 47191--47218.
\bibitem{xlstm_distill} Lukas Hauzenberger, Niklas Schmidinger, Thomas Schmied, et al. \href{https://proceedings.mlr.press/v306/hauzenberger26a.html}{\emph{Effective Distillation to Hybrid xLSTM Architectures}}. ICML 2026, pp. 40877--40909.
\bibitem{distill} Geoffrey Hinton, Oriol Vinyals, and Jeff Dean. \href{https://arxiv.org/abs/1503.02531}{\emph{Distilling the Knowledge in a Neural Network}}. 2015. arXiv:1503.02531.
\bibitem{ruler} Cheng-Ping Hsieh, Simeng Sun, Samuel Kriman, Shantanu Acharya, Dima Rekesh, Fei Jia, Yang Zhang, and Boris Ginsburg. \href{https://openreview.net/forum?id=kIoBbc76Sy}{\emph{RULER: What's the Real Context Size of Your Long-Context Language Models?}}. COLM 2024.
\bibitem{lcb} Naman Jain, King Han, Alex Gu, Wen-Ding Li, Fanjia Yan, Tianjun Zhang, Sida Wang, Armando Solar-Lezama, Koushik Sen, and Ion Stoica. \href{https://proceedings.iclr.cc/paper_files/paper/2025/hash/94074dd5a072d28ff75a76dabed43767-Abstract-Conference.html}{\emph{LiveCodeBench: Holistic and Contamination Free Evaluation of Large Language Models for Code}}. ICLR 2025.
\bibitem{mistral} Albert Q. Jiang, Alexandre Sablayrolles, Arthur Mensch, et al. \href{https://arxiv.org/abs/2310.06825}{\emph{Mistral 7B}}. 2023. arXiv:2310.06825.
\bibitem{swa_sink} Alexia Jolicoeur-Martineau, Rhea Sanjay Sukthanker, Pashmina Cameron, and Emy Gervais. \href{https://arxiv.org/abs/2608.28444}{\emph{Sliding-window beats linear attention}}. 2026. arXiv:2608.28444.
\bibitem{t2r} Jungo Kasai, Hao Peng, Yizhe Zhang, et al. \href{https://aclanthology.org/2021.emnlp-main.830/}{\emph{Finetuning Pretrained Transformers into {RNN}s}}. EMNLP 2021, pp. 10630--10643.
\bibitem{linear} Angelos Katharopoulos, Apoorv Vyas, Nikolaos Pappas, and François Fleuret. \href{https://proceedings.mlr.press/v119/katharopoulos20a.html}{\emph{Transformers are RNNs: Fast Autoregressive Transformers with Linear Attention}}. ICML 2020, pp. 5156--5165.
\bibitem{kimi} Kimi Team, Yu Zhang, Zongyu Lin, et al. \href{https://arxiv.org/abs/2510.26692}{\emph{Kimi Linear: An Expressive, Efficient Attention Architecture}}. 2025. arXiv:2510.26692.
\bibitem{vllm} Woosuk Kwon, Zhuohan Li, Siyuan Zhuang, Ying Sheng, Lianmin Zheng, Cody Hao Yu, Joseph E. Gonzalez, Hao Zhang, and Ion Stoica. \href{https://doi.org/10.1145/3600006.3613165}{\emph{Efficient Memory Management for Large Language Model Serving with PagedAttention}}. SOSP 2023, pp. 611--626.
\bibitem{liger} Disen Lan, Weigao Sun, Jiaxi Hu, Jusen Du, and Yu Cheng. \href{https://proceedings.mlr.press/v267/lan25b.html}{\emph{Liger: Linearizing Large Language Models to Gated Recurrent Structures}}. ICML 2025, pp. 32452--32466.
\bibitem{flashmorph} Disen Lan, Jianbin Zheng, Yuxi Ren, Xin Xia, Xuanda Wang, Xuefeng Xiao, Xipeng Qiu, and Yu Cheng. \href{https://arxiv.org/abs/2606.30562}{\emph{Morphing into Hybrid Attention Models}}. 2026. arXiv:2606.30562.
\bibitem{flashmorph2} Disen Lan, Xuanda Wang, Jianbin Zheng, Huafeng Kuang, Wei Tang, and Yu Cheng. \href{https://arxiv.org/abs/2611.24809}{\emph{On-Policy Morphing into Hybrid Attention Models}}. 2026. arXiv:2611.24809.
\bibitem{jamba} Barak Lenz, Opher Lieber, Alan Arazi, et al. \href{https://proceedings.iclr.cc/paper_files/paper/2025/hash/a9ed43fa31dc8b4a7d7a673d713dcb5f-Abstract-Conference.html}{\emph{Jamba: Hybrid Transformer-Mamba Language Models}}. ICLR 2025.
\bibitem{notebank} Nanbo Li, Firas Laakom, Yilan Zhang, et al. \href{https://arxiv.org/abs/2610.15715}{\emph{History Replays Itself: Unleashing Long-Context Capability in Linear Attention}}. 2026. arXiv:2610.15715.
\bibitem{imo} Thang Luong, Dawsen Hwang, Hoang H Nguyen, et al. \href{https://aclanthology.org/2025.emnlp-main.1794/}{\emph{Towards Robust Mathematical Reasoning}}. EMNLP 2025, pp. 35418--35442.
\bibitem{lizard} Chien Van Nguyen, Huy Huu Nguyen, Ruiyi Zhang, et al. \href{https://aclanthology.org/2026.acl-long.1613/}{\emph{Lizard: An Efficient Linearization Framework for Large Language Models}}. ACL 2026, pp. 34935--34948.
\bibitem{qwen35_models} Qwen Team. \href{https://huggingface.co/Qwen/Qwen3.5-0.8B}{\emph{Qwen3.5-0.8B}}, \href{https://huggingface.co/Qwen/Qwen3.5-2B}{\emph{Qwen3.5-2B}}, and \href{https://huggingface.co/Qwen/Qwen3.5-4B}{\emph{Qwen3.5-4B}}. Hugging Face model cards, 2026.
\bibitem{qwen35} Qwen Team. \href{https://qwen.ai/blog?id=qwen3.5}{\emph{Qwen3.5: Towards Native Multimodal Agents}}. Qwen blog, February 2026.
\bibitem{qwen38} Qwen Team. \href{https://huggingface.co/Qwen/Qwen3.8-27B}{\emph{Qwen3.8-27B}}. Hugging Face model card, 2026.
\bibitem{quest} Jiaming Tang, Yilong Zhao, Kan Zhu, Guangxuan Xiao, Baris Kasikci, and Song Han. \href{https://proceedings.mlr.press/v235/tang24l.html}{\emph{QUEST: Query-Aware Sparsity for Efficient Long-Context LLM Inference}}. ICML 2024, pp. 47901--47911.
\bibitem{attention} Ashish Vaswani, Noam Shazeer, Niki Parmar, Jakob Uszkoreit, Llion Jones, Aidan N. Gomez, Łukasz Kaiser, and Illia Polosukhin. \href{https://proceedings.neurips.cc/paper_files/paper/2017/hash/3f5ee243547dee91fbd053c1c4a845aa-Abstract.html}{\emph{Attention Is All You Need}}. NeurIPS 2017, pp. 5998--6008.
\bibitem{conversion} Junxiong Wang, Daniele Paliotta, Avner May, Alexander M. Rush, and Tri Dao. \href{https://proceedings.neurips.cc/paper_files/paper/2024/hash/723933067ad315269b620bc0d2c05cba-Abstract-Conference.html}{\emph{The Mamba in the Llama: Distilling and Accelerating Hybrid Models}}. NeurIPS 2024, pp. 62432--62457.
\bibitem{fla} Songlin Yang, Yu Zhang, and Zhiyuan Li. \href{https://github.com/fla-org/flash-linear-attention}{\emph{FLA: A Triton-Based Library for Hardware-Efficient Implementations of Linear Attention Mechanism}}. Software, 2024.
\bibitem{gla} Songlin Yang, Bailin Wang, Yikang Shen, Rameswar Panda, and Yoon Kim. \href{https://proceedings.mlr.press/v235/yang24ab.html}{\emph{Gated Linear Attention Transformers with Hardware-Efficient Training}}. ICML 2024, pp. 56501--56523.
\bibitem{deltanet} Songlin Yang, Bailin Wang, Yu Zhang, Yikang Shen, and Yoon Kim. \href{https://proceedings.neurips.cc/paper_files/paper/2024/hash/d13a3eae72366e61dfdc7eea82eeb685-Abstract-Conference.html}{\emph{Parallelizing Linear Transformers with the Delta Rule over Sequence Length}}. NeurIPS 2024, pp. 115491--115522.
\bibitem{gdn} Songlin Yang, Jan Kautz, and Ali Hatamizadeh. \href{https://proceedings.iclr.cc/paper_files/paper/2025/hash/4904fad153f6434a7bcf04465d4be2cc-Abstract-Conference.html}{\emph{Gated Delta Networks: Improving Mamba2 with Delta Rule}}. ICLR 2025.
\bibitem{linearquery} Wenqi Zeng, Chen Feng, and YuAng Chen. \href{https://arxiv.org/abs/2611.01909}{\emph{Who Asks, Who Answers: Linear Attention Builds the Query in Hybrid Language Models}}. 2026. arXiv:2611.01909.
\bibitem{hedgehog} Michael Zhang, Kush Bhatia, Hermann Kumbong, and Christopher Ré. \href{https://proceedings.iclr.cc/paper_files/paper/2024/hash/ebba182cb97864368fdb6ae00773a5e4-Abstract-Conference.html}{\emph{The Hedgehog \& the Porcupine: Expressive Linear Attentions with Softmax Mimicry}}. ICLR 2024.
\bibitem{lolcats} Michael Zhang, Simran Arora, Rahul Chalamala, Benjamin Spector, Alan Wu, Krithik Ramesh, Aaryan Singhal, and Christopher Ré. \href{https://proceedings.iclr.cc/paper_files/paper/2025/hash/72163d1c3c1726f1c29157d06e9e93c1-Abstract-Conference.html}{\emph{LoLCATs: On Low-Rank Linearizing of Large Language Models}}. ICLR 2025.
\bibitem{taylor} Zhongzhu Zhou, Qingyang Wu, Junxiong Wang, Mayank Mishra, Shuaiwen Leon Song, Ben Athiwaratkun, and Chenfeng Xu. \href{https://arxiv.org/abs/2606.16429}{\emph{Taylor-Calibrate: Principled Initialization for Hybrid Linear Attention Distillation}}. 2026. arXiv:2606.16429.

\end{thebibliography}
\end{document}